\documentclass{article}

\usepackage{microtype}
\usepackage{graphicx}
\usepackage{subcaption}
\usepackage{booktabs}
\usepackage{hyperref}

\usepackage[preprint]{icml2027}
\hypersetup{pdfsubject={Preprint}}
\usepackage{amsmath}
\usepackage{amssymb}
\usepackage{mathtools}
\usepackage{amsthm}
\usepackage{multirow}
\usepackage[capitalize,noabbrev]{cleveref}

\theoremstyle{plain}
\newtheorem{theorem}{Theorem}[section]
\newtheorem{proposition}[theorem]{Proposition}

\newtheorem{corollary}[theorem]{Corollary}
\theoremstyle{definition}

\theoremstyle{remark}

\icmltitlerunning{RAEV: Zero-Shot Generalization in Cooperative MARL}

\begin{document}

\twocolumn[
  \icmltitle{Zero-Shot Generalization across Team Sizes and Agent Capabilities in Cooperative Multi-Agent Reinforcement Learning}

  \icmlsetsymbol{corresponding}{*}
  \begin{icmlauthorlist}
    \icmlauthor{Hongjian Liang}{auto,mse}
    \icmlauthor{Qiyu Liu}{auto,mse}
    \icmlauthor{Zihong Gao}{auto,mse}
    \icmlauthor{Lei Hao}{auto,mse}
    \icmlauthor{Liangjun Ke}{auto,mse,corresponding}
  \end{icmlauthorlist}

  \icmlaffiliation{auto}{School of Automation Science and Engineering,\newline Xi'an Jiaotong University, Xi'an, 710000, Shaanxi, China.\newline}
  \icmlaffiliation{mse}{State Key Laboratory for Manufacturing Systems Engineering, Xi'an Jiaotong University, Xi'an, 710000, Shaanxi, China}
  \icmlcorrespondingauthor{Liangjun Ke}{\href{mailto:keljxjtu@xjtu.edu.cn}{keljxjtu@xjtu.edu.cn}}
  \icmlkeywords{Cooperative multi-agent reinforcement learning, zero-shot generalization, action-effect estimation, team coordination}
  \vskip 0.3in
]

\printAffiliationsAndNotice{\raggedright\hyphenpenalty=10000\relax\hspace*{-1.3em}}

\begin{abstract}
	Transferring coordination experience to novel teams is central to cooperative multi-agent reinforcement learning (MARL). Recent cross-task methods address varying team sizes via reusable coordination structures. However, when agent capabilities also change, the same action may produce different effects even under the same role. Without explicit capability descriptors, agents must infer from local interactions whether a familiar action falls short of or exceeds coordination demands. Because capabilities manifest through action outcomes, our key insight is to measure coordination gaps in units of the state changes an agent can achieve in one step. Building on this insight, we introduce \textbf{R}elational \textbf{A}ction-\textbf{E}ffect \textbf{V}aluation (RAEV). Each agent estimates candidate action effects from local interactions, expresses effects and task discrepancies on a common scale of achievable changes, and evaluates each action across visible relations. Theoretically, we characterize how coordination relations jointly constrain acceptable action-effect magnitudes and establish sufficient conditions for stable action selection under changes in relations, candidate actions, and effect estimates. Among methods that receive no explicit capability descriptors at execution, RAEV achieves the highest mean zero-shot score in $21$ of $24$ scenarios across Hallway, Cooperative Navigation, and SMAX. The project page is available at {\urlstyle{same}\url{https://lianghj427.github.io/RAEV-Project/}}.
\end{abstract}

\section{Introduction}

In cooperative MARL, agents make decisions from local observations to jointly maximize a shared return. Using global information during centralized training, recent value decomposition and multi-agent policy gradient methods have achieved substantial progress across complex tasks~\citep{rashid2020monotonic, yu2022surprising}. In practice, however, team composition frequently varies with task demands. In multi-robot systems, for instance, the addition, removal, or replacement of agents can simultaneously alter team size and collective capabilities~\citep{howell2024generalization}. Retraining policies for every team configuration incurs prohibitive interaction costs~\citep{liu2021coach}. Consequently, generalizing learned policies to out-of-distribution (OOD) team configurations under a consistent task objective has become a central challenge in cooperative MARL~\citep{fu2025capability}.

Variations in team size first pose a challenge to policy representation. As the number of agents changes, both the local observations each agent processes and the available interaction targets vary. Organizing these observations and target-dependent actions into entity-based representations enables a single policy network to be reused across variable entity sets~\citep{hu2021updet, nayak2023scalable}. Building on such representations, teams of different sizes can further share the subtasks or role relations required by the task, thereby transferring the learned division of labor~\citep{tian2023decompose, yao2026rolelevel}. These approaches rest on the premise that while the number of agents may vary, reusable coordination structures can persist among team members.

Yet reusing coordination relations across teams leaves individual decision-making unresolved. Even under the same role, required actions vary with capabilities. Prior multi-robot work shows capability descriptors facilitate division of labor, and shared hypernetworks map them to policy parameters~\citep{howell2024generalization, fu2025capability}. Without reliable descriptors at deployment, direct evidence comes from an agent's actions and resulting local observations. Inferring execution conditions from interaction history is thus key to dynamics transfer~\citep{yu2017preparing, kumar2021rma}.

Extending this idea to cooperative MARL, however, faces two obstacles. First, observed state changes also reflect teammates' actions, so an agent must separate what its own action adds from what would occur without it. Second, knowing an action's effect is not enough: as team size varies, an agent must coordinate with different teammates and task entities, altering which outcomes help the team. This leads to our central question: \textit{how can the same decentralized policies, trained at a single team scale and executed without capability descriptors, achieve zero-shot coordination when team size and agent capabilities shift simultaneously?}

An agent's execution capabilities fundamentally manifest in the nature and magnitude of the state changes its actions produce, as illustrated in Figure~\ref{fig:insight} in Appendix~\ref{app:insight}. Our key insight is therefore to \textit{measure coordination demands in terms of the state changes an agent can currently achieve}. Under this view, the same task discrepancy requires different actions across capabilities, and estimating these action effects online from local interactions enables agents to assess coordination demands without explicit descriptors. This perspective builds on valuing state transitions~\citep{edwards2020estimating} and decoupling desired outcomes from execution for cross-dynamics transfer~\citep{liu2022plan}. In cooperative tasks, however, a single action may simultaneously affect multiple entities, so its consequences must be evaluated across the current team's visible coordination relations.

Building on this insight, we propose \textbf{R}elational \textbf{A}ction-\textbf{E}ffect \textbf{V}aluation (RAEV). Each agent estimates the additional state changes induced by candidate actions relative to a null action using local interactions within an episode. From the available actions, RAEV estimates the range of achievable changes and uses it as a common scale to represent both action effects and task discrepancies. Each visible coordination relation then evaluates the complete consequences of each candidate action, and the agent selects the action with the highest minimum score across relations. By sharing the valuation rule across teams while updating action-effect estimates online, RAEV supports zero-shot generalization under simultaneous shifts in team size and agent capabilities without updating policy parameters.

Our contributions are as follows: \textbf{(1)} We propose RAEV, a decentralized framework that expresses coordination demands and action effects on a common scale of achievable changes, enabling zero-shot generalization across team sizes and agent capabilities without explicit capability descriptors. \textbf{(2)} We characterize how coordination relations jointly constrain acceptable action-effect magnitudes and establish sufficient conditions for stable greedy action selection under changes in relations, candidate actions, and effect estimates. \textbf{(3)} We construct eight paired transfer settings across Hallway, Cooperative Navigation, and SMAX to systematically evaluate zero-shot generalization under individual and simultaneous shifts in team size and agent capabilities.

\section{Background}

This section reviews related work on cooperative generalization and dynamics transfer, then formalizes the problem and zero-shot cross-team evaluation.

\subsection{Related Work}

How agents adapt to simultaneous changes in team size and capabilities through local interactions alone remains underexplored in cooperative MARL. Appendix~\ref{app:related} expands on the three research directions reviewed below.

\textbf{Cross-Task Generalization in Cooperative MARL.}
When team size varies, agents must process changing numbers of entities. UPDeT associates target-specific actions with their corresponding entities~\citep{hu2021updet}, while InforMARL aggregates local neighborhood information using graph neural networks~\citep{nayak2023scalable}. DT2GS and GTR further extract transferable coordination structures from subtasks and roles~\citep{tian2023decompose, yao2026rolelevel}. Extending this line of work, RAEV investigates how to select individual actions from reusable coordination relations when agent execution capabilities also shift at deployment.

\textbf{Capability-Aware Cooperation.}
When agent capabilities differ, teams must adapt individual behaviors to coordinate effectively. Some methods learn separate policies~\citep{JMLR:v25:23-0488}, while COPA uses a centralized coach to assign strategies as team composition varies~\citep{liu2021coach}. To share parameters across agents, other approaches condition a shared policy on capability information~\citep{howell2024generalization}, and CASH further uses a shared hypernetwork to generate policy parameters from robot capabilities~\citep{fu2025capability}. In contrast, RAEV shares a single policy without explicit descriptors, capturing capability differences by estimating action effects from local interaction histories.

\textbf{Action Effects and Dynamics Transfer.}
When execution dynamics are unobserved at deployment, agents can infer them from online interaction. UP-OSI estimates physical parameters such as mass and friction from recent transitions to condition a universal policy~\citep{yu2017preparing}, whereas RMA infers latent execution conditions from interaction histories~\citep{kumar2021rma}. Estimating which local state changes an agent can control directly informs action selection~\citep{corcoll2022disentangling}. In MARL, RODE leverages how actions affect the environment and other agents to construct role-specific action spaces~\citep{wang2020rode}. RAEV further evaluates candidate action effects across visible coordination relations by expressing both effects and task discrepancies relative to achievable changes.

\subsection{Decentralized Partially Observable Markov Decision Process}
We formulate fully cooperative tasks as a decentralized partially observable Markov decision process (Dec-POMDP)~\citep{bernstein2002complexity}, $\mathcal{M} = \langle \mathcal{N}, \mathcal{S}, \{\mathcal{A}^i\}_{i\in\mathcal{N}}, \{\mathcal{O}^i\}_{i\in\mathcal{N}}, \mathcal{P}, \mathcal{Z}, \mathcal{R}, \gamma \rangle$, where $\mathcal{N} = \{1, \ldots, N\}$ is the set of controlled agents, $\mathcal{S}$ is the global state space, and $\gamma$ is the discount factor. At step $t$, agent $i$ receives a local observation $o_t^i \in \mathcal{O}^i$ and selects a legal action $a_t^i \in \mathcal{A}_t^i \subseteq \mathcal{A}^i$ given its history $\tau_t^i = (o_0^i, a_0^i, \ldots, o_t^i)$. The joint action $\mathbf{a}_t$ transitions the state $s_t$ via $\mathcal{P}$, generates next observations via $\mathcal{Z}$, and yields a shared reward $r_t = \mathcal{R}(s_t, \mathbf{a}_t)$. For tasks with opponents, fixed opponent behaviors are absorbed into environment dynamics.

Under centralized training with decentralized execution (CTDE), agents share parameters $\Theta$. Given joint history $\boldsymbol{\tau}_t$, the policy factorizes as $\pi_\Theta(\mathbf{a}_t \mid \boldsymbol{\tau}_t) = \prod_{i\in\mathcal{N}} \pi_\Theta(a_t^i \mid \tau_t^i)$. Training maximizes expected discounted return $J(\Theta) = \mathbb{E}_{\mathcal{M}, \pi_\Theta}[\sum_{t=0}^{T-1} \gamma^t r_t]$. RAEV uses multi-agent proximal policy optimization (MAPPO)~\citep{yu2022surprising} with clipped policy loss $\mathcal{L}_{\mathrm{clip}}$ and a centralized critic $V_\varphi(s_t)$.

\subsection{Zero-Shot Cross-Team Generalization}
\label{sec:generalization}

We consider a family of cooperative tasks sharing the same objective but varying in team size and agent capabilities. Each scenario is parameterized as $\mathcal{M}(N,\xi)$, where $N$ is the team size and $\xi$ specifies the capability distribution and composition rule. In each episode, the team capability configuration is sampled as $\boldsymbol{\kappa}=(\kappa_1,\ldots,\kappa_N)\sim \xi(\cdot\mid N)$, where changes in $\xi$ encompass unseen values, novel combinations of known capabilities, and unseen control mappings.

Let $\mathcal{M}_{uv}=\mathcal{M}(N_u,\xi_v)$, where $u,v\in\{0,1\}$ index source ($0$) and target ($1$) conditions. A shared policy $\pi_{\widehat{\Theta}}$ is trained only on $\mathcal{M}_{00}$ and evaluated zero-shot under size ($\mathcal{M}_{10}$), capability ($\mathcal{M}_{01}$), and joint ($\mathcal{M}_{11}$) shifts. With $\widehat{\Theta}$ fixed and $\boldsymbol{\kappa}$ unobserved, agents adapt only through local interactions within each episode. Under greedy execution $\pi^{\mathrm{greedy}}_{\widehat{\Theta}}$, we measure performance using a task-specific metric $\mathcal{U}(\tau)$.
\begin{equation}
	J_{uv} = \mathbb{E}_{\mathcal{M}_{uv}, \pi^{\mathrm{greedy}}_{\widehat{\Theta}}}\!\left[\mathcal{U}(\tau)\right], \quad u,v\in\{0,1\}.
\end{equation}
Our primary focus is $J_{11}$, capturing generalization under simultaneous size and capability shifts. We next analyze how these shifts jointly shape individual action preferences.

\section{Theoretical Analysis}
\label{sec:theory}

An action must balance competing relational demands: strong enough to assist without disrupting teammates. We first characterize admissible effect magnitudes under active relations, then derive stability conditions for greedy choices under team reconfiguration and estimation errors.

\subsection{Relational Constraints on Action Effects}
\label{sec:relational_constraints}

Fix an agent $i$ and its local history at step $t$. Each candidate action $a$ induces an augmented consequence vector $z_a$, capturing its effects relative to the null action $\varnothing$ across affected entities along with associated uncertainties, with $z_\varnothing = 0$. Every visible relation $j \in \mathcal{V}$ ($\mathcal{V} \neq \emptyset$) evaluates $z_a$ along multiple facets $f=(j,r) \in \mathcal{F}$, each scoring all candidates via a shared affine function $F_f(z)$. Because an action must satisfy all facets, its quality is governed by the minimum facet score, yielding the net score relative to $\varnothing$:
\begin{equation}
	\begin{gathered}
		F_f(z) = \beta_f + w_f^\top z, \\
		S(z) = \min_{f\in\mathcal{F}} F_f(z), \qquad L(z) = S(z) - S(0).
	\end{gathered}
	\label{eq:relational_score}
\end{equation}
Let $b_f = \beta_f - \min_{h\in\mathcal{F}} \beta_h \ge 0$ denote the baseline slack of facet $f$ above the minimum null-action score. Scaling an action effect along a fixed direction can raise some facet scores while lowering others. A positive step improves the minimum score if and only if all zero-slack facets increase and all decreasing facets retain positive slack.

\begin{proposition}
	\label{prop:admissible_magnitude}
	Fix the relational coefficients, an augmented consequence direction $v$, and a required improvement $\zeta \ge 0$, with $q_f = w_f^\top v$. The magnitudes $\alpha \ge 0$ satisfying $L(\alpha v) \ge \zeta$ form the following interval:
	\begin{equation}
		\left[
		\max\!\left\{0,\; \max_{q_f > 0}\frac{\zeta - b_f}{q_f}\right\},\;
		\min_{q_f < 0}\frac{b_f - \zeta}{-q_f}
		\right],
		\label{eq:admissible_interval}
	\end{equation}
	where by convention $\min\emptyset = +\infty$ and $\max\emptyset = -\infty$. The interval is empty if there exists $f\in\mathcal{F}$ with $q_f = 0$ and $b_f < \zeta$, or if the lower bound exceeds the upper bound.
\end{proposition}

The proof of Proposition~\ref{prop:admissible_magnitude} appears in Appendix~\ref{app:proof_prop1}. Equation~\eqref{eq:admissible_interval} shows that different coordination relations can jointly impose lower and upper bounds on action-effect magnitudes. Consequently, even when an action advances the task in the desired direction, its effect may be insufficient or excessive for coordination. This motivates our use of two learnable affine facets per relation, allowing RAEV to capture preferences for intermediate effect magnitudes.

\begin{figure*}[!t]
	\centering
	\includegraphics[width=\textwidth]{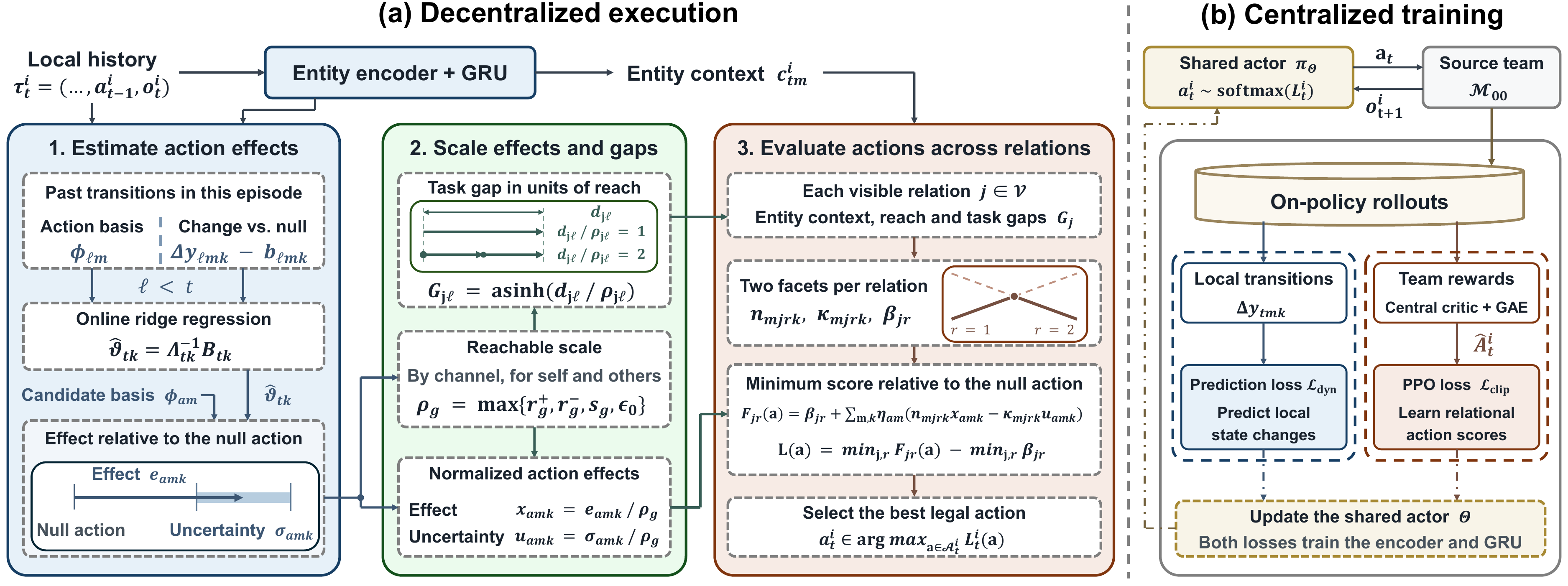}
	\caption{Overview of RAEV. (a) Decentralized execution with online action-effect estimation and relational valuation. (b) Centralized training with team returns and local transition supervision.}
	\label{fig:framework}
\end{figure*}

\subsection{Decision Stability under Team Reconfiguration}
\label{sec:decision_stability}

Team reconfiguration can change both the effects of individual actions and the coordination relations that evaluate them. The stability of an agent's preferred action therefore depends on how these changes affect the relative scores of competing actions. To make this precise, we compare a given agent's local decisions across source and target team configurations, using the same symbol for matched actions.

Let $S(a)=S(z_a)$ and $S'(a)=S'(z'_a)$ denote the source and target minimum scores before subtracting the null-action baseline. Assuming at least one matched facet pair $f\leftrightarrow f'$, let $C(a)$ and $C'(a)$ denote the minimum scores over matched facets in the two configurations. We define the following three quantities for each matched action:
\begin{equation}
	\begin{gathered}
		d(a)=C(a)-S(a), \quad h(a)=C'(a)-S'(a), \\
		\varepsilon_a=\max_{f\leftrightarrow f'}
		|F'_{f'}(z'_a)-F_f(z_a)|.
	\end{gathered}
	\label{eq:reconfig_decomp}
\end{equation}
The resulting score change decomposes as follows:
\begin{equation}
	S'(a)-S(a)=d(a)+C'(a)-C(a)-h(a),
	\label{eq:score_change}
\end{equation}
where $d(a)$ captures the gain from removing facets, $h(a)$ the loss from adding facets, and $|C'(a)-C(a)|\leq\varepsilon_a$ bounds the change in the minimum score over retained facets.

\begin{theorem}
	\label{thm:choice_preservation}
	Suppose the unique greedy source action $a^\star$ has a match in the target context, and let $\Delta_a = S(a^\star) - S(a)$. If every other matched candidate $a$ satisfies
	\begin{equation}
		\begin{aligned}
			\Delta_a >{} & \varepsilon_{a^\star} + \varepsilon_a \\
			& + \bigl(d(a) - d(a^\star)\bigr) + \bigl(h(a^\star) - h(a)\bigr),
		\end{aligned}
		\label{eq:choice_preservation}
	\end{equation}
	and every newly added candidate $b$ satisfies $S'(b) < S(a^\star) + d(a^\star) - \varepsilon_{a^\star} - h(a^\star)$, then $a^\star$ is guaranteed to remain the unique greedy choice in the target context.
\end{theorem}

The proof of Theorem~\ref{thm:choice_preservation} appears in Appendix~\ref{app:proof_thm1}. For a fixed configuration, comparing reference and estimated effects isolates how estimation errors affect greedy selection.

\begin{corollary}
	\label{cor:estimation_stability}
	Suppose all facets and candidate actions are matched one-to-one and $\varepsilon_a\leq\varepsilon$ for every action $a$. If the score margin between the best and second-best reference actions exceeds $2\varepsilon$, the greedy action is preserved. If this condition holds for every controlled agent in a fixed team, decentralized greedy execution preserves the joint action.
\end{corollary}

The proof of Corollary~\ref{cor:estimation_stability} and the tightness of the constant $2$ are established in Appendix~\ref{app:proof_cor1}. For a fixed team, action-effect estimation errors can perturb both the normalized action consequences and the relational valuation coefficients. With fixed action support and bounded total entity weights, the resulting facet discrepancy $\varepsilon_a$ admits a linear upper bound in these perturbations that does not explicitly depend on the number of background entities (Appendix~\ref{app:error_bounds}).

Equation~\eqref{eq:choice_preservation} highlights the relative impact of coordination relations. A uniform penalty preserves rankings, whereas penalizing the preferred action more heavily can reverse the choice. This motivates sharing the valuation rule across teams while reevaluating candidates under current relations and execution capabilities. Corollary~\ref{cor:estimation_stability} shows that imperfect effect estimates preserve joint decisions when score errors remain small relative to individual action margins.

\section{Methodology}

Figure~\ref{fig:framework} shows how agent $i$ processes its local history $\tau_t^i=(\ldots,a_{t-1}^i,o_t^i)$. From the outcome of $a_{t-1}^i$, the agent updates a response estimate shared across actions. An encoder maps each visible entity $m$ in $o_t^i$ to $\mathbf{p}_{tm}^i$. The agent aggregates self and neighbor features into $\mathbf{g}_t^i$ and updates $\mathbf{h}_t^i=\operatorname{GRU}(\mathbf{g}_t^i,\mathbf{h}_{t-1}^i)$. The context $c_{tm}^i=[\mathbf{p}_{tm}^i,\mathbf{h}_t^i]$ feeds background prediction and relational valuation. The agent compares action effects and task gaps on a common scale. For each legal action, it subtracts the null-action baseline from the minimum score across visible relations and facets. At test time, it selects the highest-scoring action. Algorithms~\ref{alg:train} and~\ref{alg:exec} in Appendix~\ref{app:algo} detail training and execution.

\subsection{Identifying Action Effects from Local Interactions}
\label{sec:effect_estimation}

Even under the null action, inertia and teammates' actions can alter local states. An MLP predicts the resulting background increment $b_m$ from entity context $c_m$ and dynamics observations $y_m$. RAEV models the state change in channel $k$ of entity $m$ under candidate action $a$ as:
\begin{equation}
	\Delta y_{mk} = b_{mk} + D_{amk}\phi_{am}^{\top}\vartheta_k + \epsilon_{amk},
	\quad \phi_{\varnothing m} = 0.
	\label{eq:effect_model}
\end{equation}
Here, $D_{amk}$ indicates whether action $a$ can affect channel $k$ of entity $m$. RAEV estimates the effect's sign and magnitude online through the shared response vector $\vartheta_k$. The basis $\phi_{am}$ combines action type, nominal direction, and target relation with a residual learned from these features and the observed dynamics of self ($y_0$) and entity $m$ ($y_m$). The term $\epsilon_{amk}$ captures unexplained changes.

For each completed transition $\ell<t$, the agent pairs the executed action's basis $\phi_{\ell m}=\phi_{\ell,a_\ell,m}$ with the residual state change $\Delta y_{\ell mk}-b_{\ell mk}$. Within each transition and channel, the weight $\omega_{\ell mk}$ is uniform over valid entities supported by $a_\ell$ and zero elsewhere. With a learned prior mean $\vartheta_{0k}$, weighted recursive ridge regression yields:
\begin{equation}
	\begin{aligned}
		\Lambda_{tk} &= \lambda_0 I + \sum_{\ell < t, m} \omega_{\ell mk}\phi_{\ell m}\phi_{\ell m}^{\top}, \\
		B_{tk} &= \lambda_0 \vartheta_{0k} + \sum_{\ell < t, m} \omega_{\ell mk}\phi_{\ell m}(\Delta y_{\ell mk} - b_{\ell mk}).
	\end{aligned}
	\label{eq:recursive_ridge}
\end{equation}
All candidates share the resulting response estimate $\widehat{\vartheta}_{tk} = \Lambda_{tk}^{-1} B_{tk}$. On supported channels, the predicted effect is $\mu_{amk} = \phi_{am}^{\top}\widehat{\vartheta}_{tk}$ and the uncertainty indicator is $V_{amk} = \sigma_0^2 \phi_{am}^{\top}\Lambda_{tk}^{-1}\phi_{am}$, with both set to zero elsewhere.

During training, the executed action $a_t$ and pre-execution estimate $\widehat{\vartheta}_{tk}$ yield the predicted increment $\widehat{\Delta y}_{tmk} = b_{tmk} + D_{t,a_t,m,k}\phi_{tm}^{\top}\widehat{\vartheta}_{tk}$. The next observation supervises the background model, action basis, and regression prior. We regularize the background increment $b_{tmk}$ and prior mean $\vartheta_{0k}$ to limit their magnitudes. Let $\ell_\delta$ denote the Huber loss with threshold $\delta$, $p$ the basis dimension, and $D$ the number of dynamics channels. The resulting losses are:
\begin{equation}
	\begin{gathered}
		\mathcal{L}_{\mathrm{dyn}} = \mathbb{E}_{\mathrm{tr}}\bigl[\ell_1(\widehat{\Delta y}_{tmk} - \Delta y_{tmk})\bigr], \\[4pt]
		\mathcal{L}_b = \mathbb{E}_{\mathrm{vis}}\bigl[b_{tmk}^2\bigr], \quad
		\mathcal{L}_0 = \frac{1}{Dp}\sum_{k=1}^{D}\|\vartheta_{0k}\|_2^2.
	\end{gathered}
	\label{eq:effect_losses}
\end{equation}
Here, $\mathbb{E}_{\mathrm{tr}}$ takes a weighted average over dynamics channels in valid transitions where the agent is active at step $t$ and the entity remains visible with consistent identity across consecutive frames, whereas $\mathbb{E}_{\mathrm{vis}}$ averages over active agents' visible entities and channels. Appendix~\ref{app:effect_details} details basis construction, online updates, and transition supervision.

\subsection{Scaling Demands by Reachable Change}
\label{sec:scale_normalization}

RAEV converts the predicted increments $b$ and $b+\mu_a$ into outcomes $Y^0$ and $Y^a$ in task coordinates for the null action and candidate $a$, respectively. The net effect is $e_{amk}=Y^a_{mk}-Y^0_{mk}$, with $\sigma_{amk}$ denoting $\sqrt{V_{amk}}$ in the same units. For example, suppose an agent is $6$ units from a target. If the predicted distance is $5$ under the null action and $3$ under action $a$, the net effect of $a$ on distance is $3-5=-2$ units.

We group effects by dynamics channel, separating self from other entities. For each group $g=g(m,k)$, let $r_g^\pm=\max(0,\max_g(\pm e))$ and $s_g=\max_g\sigma$ over supported legal non-null actions, with empty maxima set to zero. The reachable scale $\rho_g=\max\{r_g^+,r_g^-,s_g,\epsilon_0\}$ preserves relative strengths across targets and limits noise amplification. We set $x_{amk}=e_{amk}/\rho_g$ and $u_{amk}=\sigma_{amk}/\rho_g$.

We normalize each signed task gap $d_{j\ell}$ of relation $j$ as $G_{j\ell}=\operatorname{asinh}(d_{j\ell}/\rho_{j\ell})$, using the shared scale $\rho_{j\ell}=\rho_g$ for directly controllable quantities. In this example, if the estimated one-step reach is $2$ units, the predicted distance of $5$ under the null action yields $G_{j\ell}=\operatorname{asinh}(5/2)$. A validity flag distinguishes missing references from valid zero gaps.

Uniformly scaling effects, uncertainties, and gaps leaves $x$, $u$, and $G$ unchanged when validity flags remain fixed and $\epsilon_0$ is inactive. For a fixed nonzero gap, greater reach reduces $|G|$ even when $x$ remains unchanged.

\subsection{Evaluating Effects across Relations}
\label{sec:relational_valuation}

RAEV pairs each affected entity $m$ with every visible relation $j$. The network projects context $c_m$, reachable ranges, and task gaps into $P_m$, and the local state and task gaps of $j$'s target into $Q_j$. It then computes $H_{mj}=\operatorname{GELU}(P_m+Q_j)$. In this example, even if action $a$ changes only the agent's own state ($m=0$), pairing $P_0$ with each $Q_j$ lets RAEV consider teammates' states when assessing whether moving closer to the target benefits the team.

To capture preferences for intermediate effect magnitudes, RAEV represents each relation $j$ with two affine facets $r \in \{1,2\}$. The network generates slopes $n_{mjrk}$ and uncertainty penalties $\kappa_{mjrk}\geq 0$ from $H_{mj}$ and intercepts $\beta_{jr}$ from the self row $H_{0j}$. All candidates share these coefficients at each step. Each facet aggregates an action's effects across entities and channels. The agent takes the minimum across visible relations and facets and subtracts the null-action score:
\begin{align}
	F_{jr}(a) &= \beta_{jr} + \sum_{m,k} \eta_{am}\bigl(n_{mjrk} x_{amk} - \kappa_{mjrk} u_{amk}\bigr), \notag \\[4pt]
	L(a) &= \min_{j \in \mathcal{V},\, r} F_{jr}(a) - \min_{j \in \mathcal{V},\, r} \beta_{jr}.
	\label{eq:relational_policy}
\end{align}
The policy is $\pi_\Theta(a \mid \tau) \propto \exp L(a)$ for $a \in \mathcal{A}_t$. Among supported entities, $\eta_{am}$ assigns unit weight to self and the direct target and divides one unit equally among the rest, with $0$ elsewhere. Flattening weighted effects $\eta x$ and uncertainties $\eta u$ yields the consequence vector $z_a$ in Equation~\eqref{eq:relational_score}. Appendix~\ref{app:relation_valuation} details inputs and coefficient generation.

\subsection{Optimization Objective}
\label{sec:training}

We train RAEV on the source configuration $\mathcal{M}_{00}$ with MAPPO~\citep{yu2022surprising}. Local transitions supervise action-effect estimation and team returns guide relational valuation.

Let $\widehat{A}_t^i$ be the standardized advantage estimate, $q_t^i$ the probability ratio between the current and sampling policies for $a_t^i$, and $\bar{q}_t^i = \operatorname{clip}(q_t^i, 1 - \epsilon_\pi, 1 + \epsilon_\pi)$. Over active decisions, the PPO clipping loss is $\mathcal{L}_{\mathrm{clip}} = -\mathbb{E}_{\mathrm{act}}[\min(q_t^i \widehat{A}_t^i, \bar{q}_t^i \widehat{A}_t^i)]$. Writing $\pi_t^i(a) = \pi_\Theta(a \mid \tau_t^i)$, the entropy is $\mathcal{H}(\pi_\Theta) = -\mathbb{E}_{\mathrm{act}}[\sum_{a \in \mathcal{A}_t^i} \pi_t^i(a)\log\pi_t^i(a)]$. With the local losses in Equation~\eqref{eq:effect_losses}, the actor minimizes:
\begin{equation}
	\mathcal{L}_{\mathrm{actor}} = \mathcal{L}_{\mathrm{clip}} - c_H \mathcal{H}(\pi_\Theta) + c_d \mathcal{L}_{\mathrm{dyn}} + c_b \mathcal{L}_b + c_0 \mathcal{L}_0.
	\label{eq:actor_loss}
\end{equation}

A centralized critic fits the return target $R_t$. Letting $v_t = V_\varphi(s_t)$ and $\bar{v}_t$ denote $v_t$ clipped to $[v_t^{\mathrm{old}} - \epsilon_V, v_t^{\mathrm{old}} + \epsilon_V]$, the value loss is $\mathcal{L}_{\mathrm{critic}} = c_V \mathbb{E}_{\mathrm{val}}[\max_{v \in \{v_t, \bar{v}_t\}} \ell_{\delta_V}(v - R_t)]$.

Policy and transition-prediction losses update the entity encoder and GRU, with policy gradients stopped at action-effect estimates and derived features. At zero-shot execution, agents freeze $\widehat{\Theta}$, update GRU states and regression statistics online, and select the highest-scoring legal action.

\section{Experiments}
\label{sec:experiments}

Experiments evaluate RAEV's zero-shot performance under joint scale and capability shifts, assess component contributions through ablations, and examine how agents identify action effects from local interactions and adapt decisions to their capabilities and teammates' synchronization needs.

\subsection{Experimental Setup}
\label{sec:exp_setup}

We evaluate zero-shot generalization under joint scale and capability shifts across three cooperative JaxMARL benchmarks~\citep{rutherford2024jaxmarl}, each with one source and eight target configurations, selecting eight joint-transfer tasks for the main comparison. \textbf{(1) Hallway.} Agents reach goals simultaneously. Scaling from $3$ to $8$, we increase step sizes from $1$--$2$ to $3$--$4$ cells, apply random per-agent control reversals, or both. \textbf{(2) Cooperative Navigation.} Agents cover all landmarks. Scaling both from $5$ to $10$, we apply per-agent control rotations, wider physics ranges with distinct axis gains, or both. \textbf{(3) SMAX.} Teams coordinate attacks and healing. Scaling from $8$v$8$ to $16$v$16$, we retain Medivacs while replacing Marauders and Stalkers with Marines and Hydralisks (MH) or Stalkers and Zealots (SZ). Following Section~\ref{sec:generalization} and Appendices~\ref{app:environment_representation} and~\ref{app:transfer_tasks}, we evaluate eight capability shifts at source and expanded team sizes.

In the main comparison, RAEV and six baselines act without explicit capability descriptors. To handle varying numbers of visible entities, UPDeT~\citep{hu2021updet} aligns directed actions with entities, while InforMARL~\citep{nayak2023scalable} aggregates neighbor features over a graph. OPT~\citep{liu2024interaction}, DT2GS~\citep{tian2023decompose}, and GTR~\citep{yao2026rolelevel} reuse interaction prototypes, subtasks, and roles, respectively. CASH~\citep{fu2025capability} uses a shared affine layer. Appendix~\ref{app:cash_caps} evaluates CASH-Caps, which retains the original capability-conditioned projection and receives descriptors during training and execution.

We train each method on $\mathcal{M}_{00}$ with four seeds and evaluate each frozen final policy for $64$ episodes per configuration. We report means and sample standard deviations across seeds for Hallway and SMAX win rates and final landmark occupancy on Cooperative Navigation. Relative changes use the mean over the last $10\%$ of each method's source training evaluations. Training details appear in Appendix~\ref{app:training_protocol}. 

\begin{figure}[!t]
	\centering
	\includegraphics[width=\columnwidth]{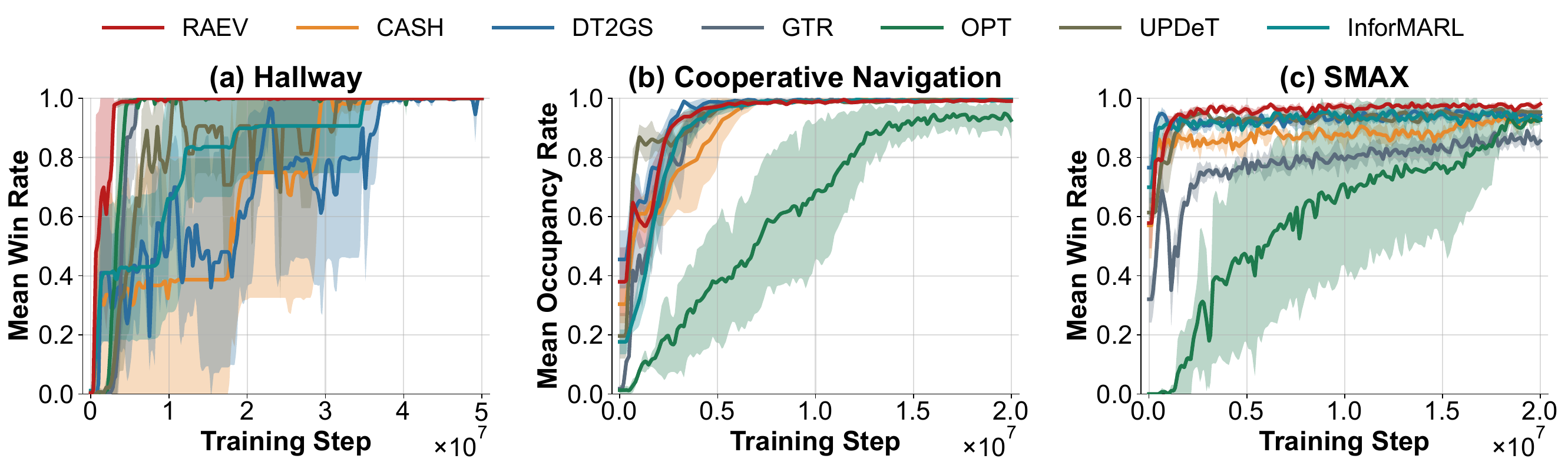}
	\caption{Learning curves on the source configuration $\mathcal{M}_{00}$.}
	\label{fig:learning_curves}
\end{figure}

\begin{table*}[!t]
	\centering
	\caption{Zero-shot results under joint shifts $\mathcal{M}_{11}$: win rate on Hallway and SMAX, occupied-landmark fraction on Cooperative Navigation.}
	\label{tab:zero_shot_results}
	\vskip 0.08in
	\footnotesize
	\setlength{\tabcolsep}{2pt}
	\renewcommand{\arraystretch}{1.15}
	\newcommand{\entry}[2]{\begin{tabular}{@{}c@{}}#1\\[-2pt]{\scriptsize(#2)}\end{tabular}}
	\newcommand{\bentry}[2]{\begin{tabular}{@{}c@{}}\textbf{#1}\\[-2pt]{\scriptsize(#2)}\end{tabular}}
	\begin{tabular*}{\textwidth}{@{\extracolsep{\fill}}llccccccc@{}}
		\toprule
		Env. & OOD Scenario & RAEV & CASH & DT2GS & GTR & InforMARL & OPT & UPDeT \\
		\midrule
		\multirow{3}{*}{\textbf{Hallway}}
		& \texttt{8a\_fast} & \bentry{61.33\,$\pm$\,12.52}{$\downarrow$38.66\%} & \entry{1.95\,$\pm$\,2.34}{$\downarrow$98.05\%} & \entry{3.12\,$\pm$\,5.26}{$\downarrow$96.87\%} & \entry{0.00\,$\pm$\,0.00}{$\downarrow$100.00\%} & \entry{6.64\,$\pm$\,5.62}{$\downarrow$93.36\%} & \entry{0.39\,$\pm$\,0.78}{$\downarrow$99.61\%} & \entry{4.30\,$\pm$\,4.30}{$\downarrow$95.70\%} \\
		& \texttt{8a\_rev} & \bentry{96.88\,$\pm$\,6.25}{$\downarrow$3.10\%} & \entry{0.78\,$\pm$\,0.90}{$\downarrow$99.22\%} & \entry{0.00\,$\pm$\,0.00}{$\downarrow$100.00\%} & \entry{0.39\,$\pm$\,0.78}{$\downarrow$99.61\%} & \entry{0.00\,$\pm$\,0.00}{$\downarrow$100.00\%} & \entry{0.39\,$\pm$\,0.78}{$\downarrow$99.61\%} & \entry{0.00\,$\pm$\,0.00}{$\downarrow$100.00\%} \\
		& \texttt{8a\_fast\_rev} & \bentry{62.11\,$\pm$\,18.68}{$\downarrow$37.88\%} & \entry{0.00\,$\pm$\,0.00}{$\downarrow$100.00\%} & \entry{0.00\,$\pm$\,0.00}{$\downarrow$100.00\%} & \entry{0.00\,$\pm$\,0.00}{$\downarrow$100.00\%} & \entry{0.00\,$\pm$\,0.00}{$\downarrow$100.00\%} & \entry{0.00\,$\pm$\,0.00}{$\downarrow$100.00\%} & \entry{0.00\,$\pm$\,0.00}{$\downarrow$100.00\%} \\
		\midrule
		\multirow{3}{*}{\begin{tabular}{@{}l@{}}\textbf{Coop.}\\\textbf{Nav.}\end{tabular}}
		& \texttt{10a10l\_rot4} & \bentry{99.06\,$\pm$\,0.40}{$\downarrow$0.14\%} & \entry{30.39\,$\pm$\,1.45}{$\downarrow$69.47\%} & \entry{23.16\,$\pm$\,1.89}{$\downarrow$76.71\%} & \entry{25.43\,$\pm$\,2.90}{$\downarrow$74.45\%} & \entry{20.82\,$\pm$\,3.39}{$\downarrow$79.05\%} & \entry{20.70\,$\pm$\,4.69}{$\downarrow$77.86\%} & \entry{27.97\,$\pm$\,0.75}{$\downarrow$71.94\%} \\
		& \texttt{10a10l\_wide\_aniso} & \entry{95.12\,$\pm$\,1.52}{$\downarrow$4.11\%} & \entry{95.12\,$\pm$\,1.52}{$\downarrow$4.45\%} & \entry{96.91\,$\pm$\,0.83}{$\downarrow$2.54\%} & \entry{95.20\,$\pm$\,2.21}{$\downarrow$4.36\%} & \entry{85.86\,$\pm$\,7.01}{$\downarrow$13.60\%} & \entry{72.70\,$\pm$\,17.42}{$\downarrow$22.24\%} & \bentry{96.95\,$\pm$\,0.30}{$\downarrow$2.75\%} \\
		& \texttt{10a10l\_combined} & \bentry{90.90\,$\pm$\,1.89}{$\downarrow$8.37\%} & \entry{29.45\,$\pm$\,1.35}{$\downarrow$70.42\%} & \entry{22.97\,$\pm$\,0.22}{$\downarrow$76.90\%} & \entry{25.16\,$\pm$\,2.02}{$\downarrow$74.72\%} & \entry{22.11\,$\pm$\,3.58}{$\downarrow$77.75\%} & \entry{20.51\,$\pm$\,4.46}{$\downarrow$78.06\%} & \entry{27.23\,$\pm$\,1.68}{$\downarrow$72.69\%} \\
		\midrule
		\multirow{2}{*}{\textbf{SMAX}}
		& \texttt{16v16\_mh} & \bentry{49.61\,$\pm$\,1.97}{$\downarrow$49.03\%} & \entry{7.42\,$\pm$\,3.46}{$\downarrow$92.00\%} & \entry{11.33\,$\pm$\,2.67}{$\downarrow$87.98\%} & \entry{4.30\,$\pm$\,1.97}{$\downarrow$95.01\%} & \entry{4.69\,$\pm$\,3.38}{$\downarrow$95.00\%} & \entry{3.52\,$\pm$\,1.97}{$\downarrow$96.16\%} & \entry{6.25\,$\pm$\,2.85}{$\downarrow$93.43\%} \\
		& \texttt{16v16\_sz} & \bentry{95.70\,$\pm$\,3.46}{$\downarrow$1.67\%} & \entry{72.27\,$\pm$\,4.30}{$\downarrow$22.09\%} & \entry{62.89\,$\pm$\,2.34}{$\downarrow$33.28\%} & \entry{64.45\,$\pm$\,3.91}{$\downarrow$25.14\%} & \entry{66.80\,$\pm$\,6.55}{$\downarrow$28.75\%} & \entry{73.44\,$\pm$\,18.79}{$\downarrow$19.87\%} & \entry{51.17\,$\pm$\,6.80}{$\downarrow$46.25\%} \\
		\bottomrule
	\end{tabular*}
\end{table*}

\subsection{Zero-Shot Cross-Team Generalization}
\label{sec:zero_shot}

Figure~\ref{fig:learning_curves} shows all seven methods learn effective cooperative policies on the source $\mathcal{M}_{00}$. On Hallway, all exceed a $99.5\%$ win rate. On Cooperative Navigation, six exceed a $99\%$ occupied-landmark fraction while OPT reaches $93.49\%$. On SMAX, six exceed a $90\%$ win rate while GTR reaches $86.09\%$. Strong source performance under a unified protocol provides a basis for comparing OOD generalization.

\textbf{Team-size shift.} Table~\ref{tab:size_shift_results} in Appendix~\ref{app:single_shift_results} shows RAEV retains source performance across all $\mathcal{M}_{10}$ scenarios. When Hallway scales from $3$ to $8$ agents, RAEV maintains a $100\%$ win rate, whereas GTR and DT2GS drop by $0.39\%$ and $19.57\%$ from their source means. When team size doubles, RAEV achieves a $99.22\%$ occupied-landmark fraction on Cooperative Navigation and a $99.22\%$ win rate on SMAX.

\textbf{Capability shift.} Table~\ref{tab:capability_shift_results} in Appendix~\ref{app:single_shift_results} shows RAEV leads in $10$ of $12$ scenarios on $\mathcal{M}_{01}$, with the widest margin under control-direction shifts. RAEV achieves $100\%$ on Hallway with random polarity and Cooperative Navigation with independent rotation, whereas the strongest baseline, CASH, drops by $85.16\%$ and $70.89\%$, respectively. When Hallway step length increases to $3$--$4$ cells, RAEV's win rate drops by $10.92\%$, versus $64.45\%$ for runner-up UPDeT.

\textbf{Joint shift.} Table~\ref{tab:zero_shot_results} shows that RAEV achieves the highest score and the smallest relative drop in $7$ of $8$ scenarios on $\mathcal{M}_{11}$. On $10$-agent Cooperative Navigation with independent per-agent control rotations, the occupied-landmark fraction drops by $0.14\%$ for RAEV versus $69.47\%$ for CASH relative to their respective source performance. On large-step Hallway, scaling the team from $3$ to $8$ agents increases RAEV's win-rate drop from $10.92\%$ to $38.66\%$. On 16v16 SMAX with allied Marines and Hydralisks, RAEV's win rate falls to $49.61\%$, a $49.03\%$ relative drop compared with an $87.98\%$ drop for the runner-up DT2GS.

\begin{figure}[t]
	\centering
	\includegraphics[width=\columnwidth]{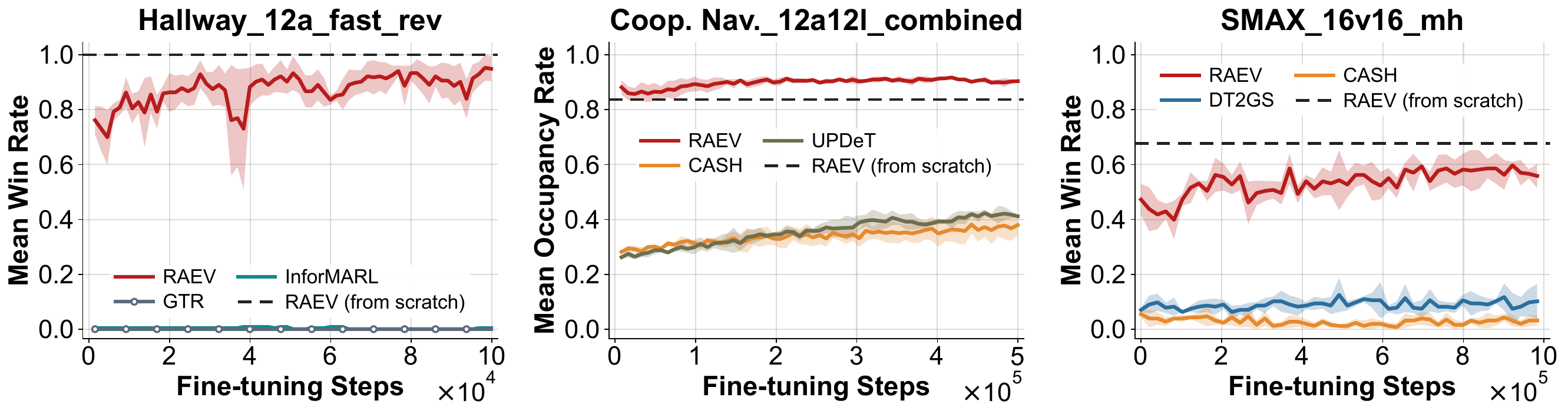}
	\caption{Fine-tuning performance across joint-shift scenarios.}
	\label{fig:fine_tuning}
\end{figure}

Three representative rollouts in Appendix~\ref{app:rollout_analysis} illustrate how RAEV adapts to joint shifts. On Hallway, Figure~\ref{fig:hallway_rollout} shows that A2 moves back from cell $9$ to cell $12$ at step $1$ under both policies. Updating its action-effect estimate from this displacement, RAEV's A2 returns to cell $9$ at step $2$, whereas GTR's A2 continues moving back to cell $15$. All $8$ RAEV agents arrive simultaneously at step $5$. On Cooperative Navigation, Figure~\ref{fig:spread_rollout} shows that both teams initially occupy $3$ landmarks, and by step $5$ the occupied-landmark fraction reaches $80\%$ for RAEV versus $20\%$ for CASH. Next, A6 takes over A3's original landmark while A3 moves between two adjacent landmarks to occupy both simultaneously. RAEV maintains full occupancy from step $8$ onward, whereas CASH peaks at only $50\%$. On SMAX, Figure~\ref{fig:smax_rollout} illustrates that the team value of the same healing amount depends on whether the target is an ally or an enemy. RAEV's Medivac switches from an enemy Hydralisk to an injured allied Marine, restoring $10$ health twice, whereas DT2GS's healing beam remains directed at the enemy Hydralisk. By frame $52$, RAEV retains $10$ combat units and $4$ Medivacs, while DT2GS has only $3$ Medivacs left.

RAEV ranks first in $21$ of $24$ main comparisons, trailing only on Cooperative Navigation with altered dynamics but no control rotation. With $10$ agents and anisotropic thrust, it trails UPDeT by $1.83$ percentage points. One-step reach may not reflect stopping distance. To test whether RAEV can match a baseline with explicit capability descriptors, we compare it with CASH-Caps in Appendix~\ref{app:cash_caps}. RAEV trails in seven SMAX scenarios and ties in one, yet leads every baseline, including CASH-Caps, by over $60$ percentage points across all eight control-direction shifts. Online identification helps RAEV adapt to unfamiliar controls.

\begin{table*}[t]
	\centering
	\caption{Zero-shot ablation results under joint shifts $\mathcal{M}_{11}$ (mean $\pm$ SD, \%).}
	\label{tab:raev_ablation}
	\small
	\setlength{\tabcolsep}{2pt}
	\begin{tabular*}{\textwidth}{@{\extracolsep{\fill}}llcccccc@{}}
		\toprule
		Env. & Config & RAEV & w/o Online ID & w/o Scaling & w/o Dual Facets & w/o Min Agg. & Pooled MLP \\
		\midrule
		\multirow{3}{*}{\textbf{Hallway}}
		& \texttt{8a\_fast}      & \textbf{61.33 $\pm$ 12.52} & 15.23 $\pm$ 9.32 & 14.06 $\pm$ 6.63 & 13.28 $\pm$ 21.44 & 18.36 $\pm$ 25.59 & 39.84 $\pm$ 20.03 \\
		& \texttt{8a\_rev}       & \textbf{96.88 $\pm$ 6.25} & 0.00 $\pm$ 0.00 & 48.05 $\pm$ 52.92 & 39.84 $\pm$ 37.29 & 51.95 $\pm$ 39.54 & 77.34 $\pm$ 45.31 \\
		& \texttt{8a\_fast\_rev} & \textbf{62.11 $\pm$ 18.68} & 0.00 $\pm$ 0.00 & 8.59 $\pm$ 8.12 & 16.02 $\pm$ 20.67 & 12.89 $\pm$ 20.59 & 36.72 $\pm$ 26.59 \\
		\midrule
		\multirow{3}{*}{\begin{tabular}{@{}l@{}}\textbf{Cooperative}\\\textbf{Navigation}\end{tabular}}
		& \texttt{10a10l\_rot4}        & \textbf{99.06 $\pm$ 0.40} & 28.63 $\pm$ 2.04 & 97.70 $\pm$ 1.00 & 97.58 $\pm$ 0.77 & 96.76 $\pm$ 0.50 & 94.88 $\pm$ 3.06 \\
		& \texttt{10a10l\_wide\_aniso} & \textbf{95.12 $\pm$ 1.52} & 93.13 $\pm$ 2.53 & 86.37 $\pm$ 0.71 & 89.22 $\pm$ 1.96 & 92.11 $\pm$ 1.83 & 88.79 $\pm$ 2.99 \\
		& \texttt{10a10l\_combined}    & \textbf{90.90 $\pm$ 1.89} & 28.28 $\pm$ 2.13 & 81.21 $\pm$ 0.88 & 85.00 $\pm$ 3.72 & 86.99 $\pm$ 2.32 & 81.91 $\pm$ 6.65 \\
		\midrule
		\multirow{2}{*}{\textbf{SMAX}}
		& \texttt{16v16\_mh} & \textbf{49.61 $\pm$ 1.97} & 0.00 $\pm$ 0.00 & 41.80 $\pm$ 3.46 & 43.36 $\pm$ 6.17 & 44.14 $\pm$ 4.49 & 48.44 $\pm$ 8.75 \\
		& \texttt{16v16\_sz} & \textbf{95.70 $\pm$ 3.46} & 74.61 $\pm$ 15.85 & 90.62 $\pm$ 4.94 & 91.80 $\pm$ 5.16 & 91.80 $\pm$ 4.11 & 88.67 $\pm$ 5.76 \\
		\bottomrule
	\end{tabular*}
\end{table*}

\subsection{Cross-Team Adaptation with Limited Interaction}
\label{sec:fine_tuning}

Figure~\ref{fig:fine_tuning} shows that RAEV outperforms both baselines across all three joint shifts under equal fine-tuning budgets. Dashed lines show the reference scores for RAEV trained from scratch. On $12$-agent Hallway, RAEV's win rate rises from $74.61\%$ to $93.65\%$ in $0.1$M steps, within $6.35$ percentage points of $100\%$, while GTR and InforMARL stay below $1\%$. After transfer from $5$ to $12$ agents on Cooperative Navigation, RAEV's landmark occupancy rises from $86.63\%$ to $90.18\%$ in $0.5$M steps, ending $6.48$ percentage points above the $20$M-step reference ($83.70\%$). This early lead suggests that RAEV's five-agent strategy of targeting uncovered landmarks remains useful under rotated controls. UPDeT gains $14.82$ percentage points but reaches only $41.70\%$. On 16v16 SMAX, RAEV improves across all four seeds. Its mean win rate rises from $44.27\%$ to $56.51\%$ in $1$M steps, $11.16$ percentage points below the $20$M-step reference ($67.67\%$), while DT2GS improves from $8.59\%$ to $9.38\%$. These results suggest that RAEV can adapt learned coordination strategies to new teams with limited additional interaction.

\subsection{Ablation Studies}
\label{sec:ablations}

Figure~\ref{fig:ablation_learning_curves} in Appendix~\ref{app:ablation_training} shows that all five variants described in Appendix~\ref{app:ablations} finish training within $1.51$ percentage points of RAEV across the three source tasks. RAEV achieves the highest mean score across all eight joint shifts in Table~\ref{tab:raev_ablation}. Removing online identification causes the largest drop in six scenarios, cutting the win rate from $49.61\%$ to $0\%$ on SMAX with Marines and Hydralisks. On $10$-agent Cooperative Navigation, disabling identification and fixing the reachable scale reduce occupancy by $70.43$ and $1.36$ percentage points, respectively, under rotated controls. With broader motion ranges and anisotropic thrust alone, the losses are $1.99$ and $8.75$ points. On Hallway, all six policies achieve $100\%$ synchronization on the three-agent source task. With eight agents and larger steps, RAEV achieves $61.33\%$, compared with $39.84\%$ for the pooled MLP, $13.28\%$ for a single facet, and $18.36\%$ for mean aggregation. These results suggest that identification and scaling address changes in action direction and magnitude, while relational valuation helps transfer synchronization strategies to larger teams with different capabilities.

\begin{figure}[t]
	\centering
	\includegraphics[width=\columnwidth]{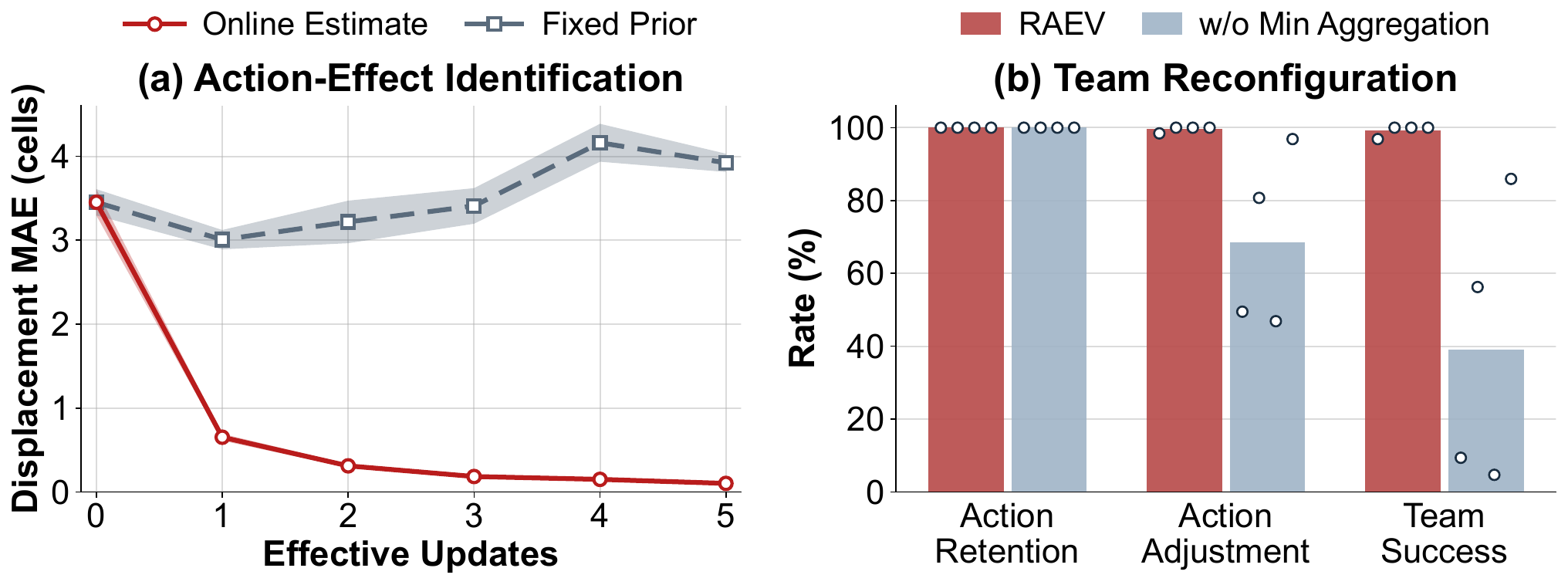}
	\caption{(a) Displacement mean absolute error (MAE) and (b) coordination after team expansion on Hallway.}
	\label{fig:identification_coordination}
\end{figure}

\subsection{From Action Effects to Coordination}
\label{sec:mechanism_analysis}

On Hallway with step sizes $3$--$4$ and control reversals, RAEV correctly predicts the sign of every nonzero displacement after one effective update. In Figure~\ref{fig:identification_coordination}(a), MAE falls from $3.45$ to $0.65$ cells versus $3.01$ for the fixed prior. Substituting observed displacements changes the preferred action in $1.02\%$ of decisions, down from $46.97\%$, so residual errors rarely affect action choice. In Figure~\ref{fig:action_effect_identification} of Appendix~\ref{app:additional_identification}, RAEV's MAE falls below the prior's after one update on Cooperative Navigation and nine health-channel updates on SMAX. After expansion from $3$ to $5$ agents in Figure~\ref{fig:identification_coordination}(b), RAEV and w/o Min Aggregation both advance if all need one step. If one newcomer needs two, original agents wait in $99.61\%$ versus $68.49\%$ of cases, yielding $99.22\%$ versus $39.06\%$ team success. When reevaluated as in Appendix~\ref{app:mechanism_analysis}, the original relations alone favor waiting in $760$ of $765$ switches.

\begin{figure}[t]
	\centering
	\includegraphics[width=\columnwidth]{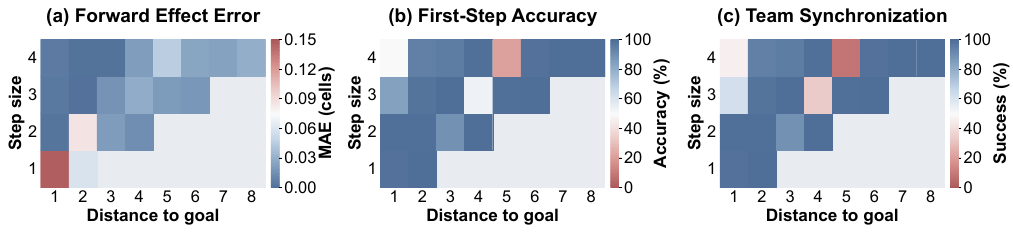}
	\caption{Prediction and coordination by step size and goal distance. Gray cells are unreachable in two steps.}
	\label{fig:action_preferences}
\end{figure}

Across $20$ reachable conditions in Figure~\ref{fig:action_preferences}, first-step accuracy is $88.96\%$ and synchronization $86.05\%$. Of all synchronization failures, $89.50\%$ occur at step sizes $s\in\{3,4\}$ and distances $d\in\{1,s+1\}$. At $s=4$, the agent must wait at $d=4$ but advance at $d=5$. Despite displacement MAE below $0.05$ cells, accuracy drops from $99.22\%$ to $21.48\%$ and synchronization from $99.22\%$ to $8.59\%$. RAEV can thus misjudge whether it can wait another step. Scaling by a larger reach may mask this one-cell difference.

\section{Conclusion}
\label{sec:conclusion}

We studied zero-shot generalization in cooperative MARL under joint team-size and capability shifts. RAEV estimates action effects online from local interactions, scales coordination demands by each agent's reach, and maximizes the minimum score across visible relations. Our analysis characterizes admissible effect magnitudes and establishes sufficient conditions for stable action selection under team reconfiguration and estimation errors. Among policies without capability descriptors, RAEV ranks first in $21$ of $24$ scenarios ($7$ of $8$ joint shifts). Across all eight scenarios with reversed or rotated controls, it outperforms the strongest baseline by over $60$ percentage points. On Hallway, agents taking large steps can predict displacement accurately yet misjudge whether they can wait. To guide this decision, future work could use predicted effects and teammate trajectories to estimate how many steps each agent needs.

\section*{AI Use Statement}

In this work, we used generative AI tools for grammar correction, occasional text rewriting, and data visualization. We did not use generative AI tools to generate scientific ideas, design experiments, analyze data, implement algorithms, or produce experimental results. The remaining required disclosure tasks were not applicable to this work. We also occasionally used generative AI tools to support bibliographic searches. All AI-assisted material was carefully reviewed and revised by the authors. We verified suggested references against their original sources and checked AI-assisted visualizations against the underlying experimental data. We take full responsibility for the final content of this work, including all text, claims, and artifacts produced with the aid of generative AI.

\bibliography{references}

\begin{thebibliography}{31}
\providecommand{\natexlab}[1]{#1}
\providecommand{\url}[1]{\texttt{#1}}
\expandafter\ifx\csname urlstyle\endcsname\relax
  \providecommand{\doi}[1]{doi: #1}\else
  \providecommand{\doi}{doi: \begingroup \urlstyle{rm}\Url}\fi

\bibitem[Bernstein et~al.(2002)Bernstein, Givan, Immerman, and
  Zilberstein]{bernstein2002complexity}
Bernstein, D.~S., Givan, R., Immerman, N., and Zilberstein, S.
\newblock The complexity of decentralized control of {Markov} decision
  processes.
\newblock \emph{Mathematics of Operations Research}, 27\penalty0 (4):\penalty0
  819--840, 2002.

\bibitem[Corcoll \& Vicente(2022)Corcoll and Vicente]{corcoll2022disentangling}
Corcoll, O. and Vicente, R.
\newblock Disentangling controlled effects for hierarchical reinforcement
  learning.
\newblock In \emph{Conference on Causal Learning and Reasoning}, pp.\
  178--200. PMLR, 2022.

\bibitem[Edwards et~al.(2020)Edwards, Sahni, Liu, Hung, Jain, Wang, Ecoffet,
  Miconi, Isbell, and Yosinski]{edwards2020estimating}
Edwards, A., Sahni, H., Liu, R., Hung, J., Jain, A., Wang, R., Ecoffet, A.,
  Miconi, T., Isbell, C., and Yosinski, J.
\newblock Estimating {$Q(s,s')$} with deep deterministic dynamics gradients.
\newblock In \emph{International Conference on Machine Learning}, pp.\
  2825--2835. PMLR, 2020.

\bibitem[Foerster et~al.(2018)Foerster, Farquhar, Afouras, Nardelli, and
  Whiteson]{foerster2018counterfactual}
Foerster, J., Farquhar, G., Afouras, T., Nardelli, N., and Whiteson, S.
\newblock Counterfactual multi-agent policy gradients.
\newblock In \emph{Proceedings of the AAAI Conference on Artificial
  Intelligence}, volume~32, 2018.

\bibitem[Fu et~al.(2025)Fu, Jain, Howell, and Ravichandar]{fu2025capability}
Fu, K., Jain, S.~A., Howell, P., and Ravichandar, H.
\newblock Capability-aware shared hypernetworks for flexible heterogeneous
  multi-robot coordination.
\newblock \emph{arXiv preprint arXiv:2501.06058}, 2025.

\bibitem[Harrison et~al.(2018)Harrison, Sharma, and Pavone]{harrison2018meta}
Harrison, J., Sharma, A., and Pavone, M.
\newblock Meta-learning priors for efficient online {Bayesian} regression.
\newblock In \emph{International Workshop on the Algorithmic Foundations of
  Robotics}, pp.\  318--337. Springer, 2018.

\bibitem[Howell et~al.(2024)Howell, Rudolph, Torbati, Fu, and
  Ravichandar]{howell2024generalization}
Howell, P., Rudolph, M., Torbati, R., Fu, K., and Ravichandar, H.
\newblock Generalization of heterogeneous multi-robot policies via awareness
  and communication of capabilities.
\newblock \emph{arXiv preprint arXiv:2401.13127}, 2024.

\bibitem[Hu et~al.(2020)Hu, Lerer, Peysakhovich, and Foerster]{hu2020other}
Hu, H., Lerer, A., Peysakhovich, A., and Foerster, J.
\newblock “{Other-Play}” for zero-shot coordination.
\newblock In \emph{International Conference on Machine Learning}, pp.\
  4399--4410. PMLR, 2020.

\bibitem[Hu et~al.(2021)Hu, Zhu, Chang, and Liang]{hu2021updet}
Hu, S., Zhu, F., Chang, X., and Liang, X.
\newblock {UPDeT}: Universal multi-agent reinforcement learning via policy
  decoupling with transformers.
\newblock \emph{arXiv preprint arXiv:2101.08001}, 2021.

\bibitem[Ingebrand et~al.(2024)Ingebrand, Zhang, and Topcu]{ingebrand2024zero}
Ingebrand, T., Zhang, A., and Topcu, U.
\newblock Zero-shot reinforcement learning via function encoders.
\newblock \emph{arXiv preprint arXiv:2401.17173}, 2024.

\bibitem[Ingebrand et~al.(2025)Ingebrand, Thorpe, and
  Topcu]{ingebrand2025function}
Ingebrand, T., Thorpe, A.~J., and Topcu, U.
\newblock Function encoders: A principled approach to transfer learning in
  {Hilbert} spaces.
\newblock \emph{arXiv preprint arXiv:2501.18373}, 2025.

\bibitem[Iqbal \& Sha(2019)Iqbal and Sha]{iqbal2019actor}
Iqbal, S. and Sha, F.
\newblock Actor-attention-critic for multi-agent reinforcement learning.
\newblock In \emph{International Conference on Machine Learning}, pp.\
  2961--2970. PMLR, 2019.

\bibitem[Iqbal et~al.(2021)Iqbal, De~Witt, Peng, B{\"o}hmer, Whiteson, and
  Sha]{iqbal2021randomized}
Iqbal, S., De~Witt, C. A.~S., Peng, B., B{\"o}hmer, W., Whiteson, S., and Sha,
  F.
\newblock Randomized entity-wise factorization for multi-agent reinforcement
  learning.
\newblock In \emph{International Conference on Machine Learning}, pp.\
  4596--4606. PMLR, 2021.

\bibitem[Koh et~al.(2025)Koh, Oh, Kim, Shin, Kim, Jang, Lee, and
  Yun]{koh2025flickerfusion}
Koh, W., Oh, W., Kim, S., Shin, S., Kim, H., Jang, J., Lee, J., and Yun, S.-Y.
\newblock {FlickerFusion}: Intra-trajectory domain generalizing multi-agent
  reinforcement learning.
\newblock In \emph{International Conference on Learning Representations},
  volume 2025, pp.\  58901--58938, 2025.

\bibitem[Kumar et~al.(2021)Kumar, Fu, Pathak, and Malik]{kumar2021rma}
Kumar, A., Fu, Z., Pathak, D., and Malik, J.
\newblock {RMA}: Rapid motor adaptation for legged robots.
\newblock \emph{arXiv preprint arXiv:2107.04034}, 2021.

\bibitem[Liu et~al.(2021)Liu, Liu, Stone, Garg, Zhu, and
  Anandkumar]{liu2021coach}
Liu, B., Liu, Q., Stone, P., Garg, A., Zhu, Y., and Anandkumar, A.
\newblock Coach-player multi-agent reinforcement learning for dynamic team
  composition.
\newblock In \emph{International Conference on Machine Learning}, pp.\
  6860--6870. PMLR, 2021.

\bibitem[Liu et~al.(2022)Liu, Zhu, Zhuang, Zhang, Hao, Yu, and
  Wang]{liu2022plan}
Liu, M., Zhu, Z., Zhuang, Y., Zhang, W., Hao, J., Yu, Y., and Wang, J.
\newblock Plan your target and learn your skills: Transferable state-only
  imitation learning via decoupled policy optimization.
\newblock \emph{arXiv preprint arXiv:2203.02214}, 2022.

\bibitem[Liu et~al.(2024)Liu, Song, Zhou, Yu, Chen, Feng, and
  Song]{liu2024interaction}
Liu, S., Song, J., Zhou, Y., Yu, N., Chen, K., Feng, Z., and Song, M.
\newblock Interaction pattern disentangling for multi-agent reinforcement
  learning.
\newblock \emph{IEEE Transactions on Pattern Analysis and Machine
  Intelligence}, 46\penalty0 (12):\penalty0 8157--8172, 2024.

\bibitem[Nayak et~al.(2023)Nayak, Choi, Ding, Dolan, Gopalakrishnan, and
  Balakrishnan]{nayak2023scalable}
Nayak, S., Choi, K., Ding, W., Dolan, S., Gopalakrishnan, K., and Balakrishnan,
  H.
\newblock Scalable multi-agent reinforcement learning through intelligent
  information aggregation.
\newblock In \emph{International Conference on Machine Learning}, pp.\
  25817--25833. PMLR, 2023.

\bibitem[Rahman et~al.(2021)Rahman, Hopner, Christianos, and
  Albrecht]{rahman2021towards}
Rahman, M.~A., Hopner, N., Christianos, F., and Albrecht, S.~V.
\newblock Towards open ad hoc teamwork using graph-based policy learning.
\newblock In \emph{International Conference on Machine Learning}, pp.\
  8776--8786. PMLR, 2021.

\bibitem[Rashid et~al.(2020)Rashid, Samvelyan, De~Witt, Farquhar, Foerster, and
  Whiteson]{rashid2020monotonic}
Rashid, T., Samvelyan, M., De~Witt, C.~S., Farquhar, G., Foerster, J., and
  Whiteson, S.
\newblock Monotonic value function factorisation for deep multi-agent
  reinforcement learning.
\newblock \emph{Journal of Machine Learning Research}, 21\penalty0
  (178):\penalty0 1--51, 2020.

\bibitem[Rutherford et~al.(2024)Rutherford, Ellis, Gallici, Cook, Lupu,
  Ingvarsson, Willi, Hammond, Khan, de~Witt, et~al.]{rutherford2024jaxmarl}
Rutherford, A., Ellis, B., Gallici, M., Cook, J., Lupu, A., Ingvarsson, G.,
  Willi, T., Hammond, R., Khan, A., de~Witt, C.~S., et~al.
\newblock {JaxMARL}: Multi-agent {RL} environments and algorithms in {JAX}.
\newblock \emph{Advances in Neural Information Processing Systems},
  37:\penalty0 50925--50951, 2024.

\bibitem[Tian et~al.(2023)Tian, Chen, Hu, Li, Zhang, Wu, Peng, Guo, Du, Guo,
  et~al.]{tian2023decompose}
Tian, Z., Chen, R., Hu, X., Li, L., Zhang, R., Wu, F., Peng, S., Guo, J., Du,
  Z., Guo, Q., et~al.
\newblock Decompose a task into generalizable subtasks in multi-agent
  reinforcement learning.
\newblock \emph{Advances in Neural Information Processing Systems},
  36:\penalty0 78514--78532, 2023.

\bibitem[Wang et~al.(2020{\natexlab{a}})Wang, Dong, Lesser, and
  Zhang]{wang2020roma}
Wang, T., Dong, H., Lesser, V., and Zhang, C.
\newblock {ROMA}: Multi-agent reinforcement learning with emergent roles.
\newblock \emph{arXiv preprint arXiv:2003.08039}, 2020{\natexlab{a}}.

\bibitem[Wang et~al.(2020{\natexlab{b}})Wang, Gupta, Mahajan, Peng, Whiteson,
  and Zhang]{wang2020rode}
Wang, T., Gupta, T., Mahajan, A., Peng, B., Whiteson, S., and Zhang, C.
\newblock {RODE}: Learning roles to decompose multi-agent tasks.
\newblock \emph{arXiv preprint arXiv:2010.01523}, 2020{\natexlab{b}}.

\bibitem[Xu et~al.(2026)Xu, Zhou, Pan, Deng, Liu, Chen, and
  Yao]{xu2026dynamics}
Xu, Z., Zhou, W., Pan, X., Deng, N., Liu, C., Chen, Q., and Yao, C.
\newblock Dynamics are learned, not told: Semi-supervised discovery of latent
  dynamics geometries for zero-shot policy adaptation.
\newblock \emph{arXiv preprint arXiv:2606.02280}, 2026.

\bibitem[Yang et~al.(2018)Yang, Luo, Li, Zhou, Zhang, and Wang]{yang2018mean}
Yang, Y., Luo, R., Li, M., Zhou, M., Zhang, W., and Wang, J.
\newblock Mean field multi-agent reinforcement learning.
\newblock In \emph{International Conference on Machine Learning}, pp.\
  \mbox{5571--5580}. PMLR, 2018.

\bibitem[Yao et~al.(2026)Yao, Lin, Song, Wu, Yang, Ma, and
  Lv]{yao2026rolelevel}
Yao, C., Lin, Y., Song, S., Wu, H., Yang, S., Ma, Y., and Lv, K.
\newblock Role-level inductive bias for cross-task generalization in
  multi-agent reinforcement learning.
\newblock In \emph{Forty-third International Conference on Machine Learning},
  2026.
\newblock URL \url{https://openreview.net/forum?id=oz8kFbXdpj}.

\bibitem[Yu et~al.(2022)Yu, Velu, Vinitsky, Gao, Wang, Bayen, and
  Wu]{yu2022surprising}
Yu, C., Velu, A., Vinitsky, E., Gao, J., Wang, Y., Bayen, A., and Wu, Y.
\newblock The surprising effectiveness of {PPO} in cooperative multi-agent
  games.
\newblock \emph{Advances in Neural Information Processing Systems},
  35:\penalty0 24611--24624, 2022.

\bibitem[Yu et~al.(2017)Yu, Tan, Liu, and Turk]{yu2017preparing}
Yu, W., Tan, J., Liu, C.~K., and Turk, G.
\newblock Preparing for the unknown: Learning a universal policy with online
  system identification.
\newblock \emph{arXiv preprint arXiv:1702.02453}, 2017.

\bibitem[Zhong et~al.(2024)Zhong, Kuba, Feng, Hu, Ji, and
  Yang]{JMLR:v25:23-0488}
Zhong, Y., Kuba, J.~G., Feng, X., Hu, S., Ji, J., and Yang, Y.
\newblock Heterogeneous-agent reinforcement learning.
\newblock \emph{Journal of Machine Learning Research}, 25\penalty0
  (32):\penalty0 1--67, 2024.
\newblock URL \url{http://jmlr.org/papers/v25/23-0488.html}.

\end{thebibliography}
\bibliographystyle{icml2027}

\newpage
\appendix
\onecolumn
\section{Illustrative Example of the Core Insight}
\label{app:insight}

\begin{figure*}[h]
	\centering
	\includegraphics[width=\textwidth]{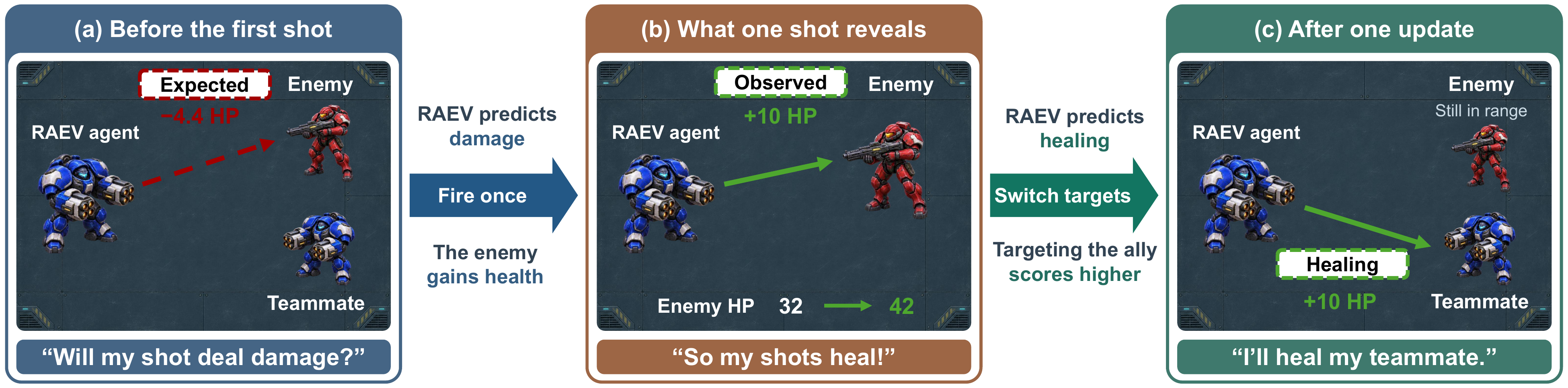}
	\caption{From firing at an enemy to healing a teammate.}
	\label{fig:insight}
\end{figure*}

Figure~\ref{fig:insight} shows a Marauder firing its first shot at an enemy in the SMAX role-swap scenario. Expecting $4.4$ damage, it instead observes the enemy's health rise from $32$ to $42$. That single shot reveals its healing capability and updates the predicted action effect online. Consequently, targeting an injured teammate scores higher even with the enemy in range, prompting the agent to redirect its next shot and restore $10$ HP. The effect of firing has changed, yet the goal of weakening enemies and protecting teammates has not. This motivates our core insight that \textbf{capability is fundamentally defined by the outcomes an action produces, enabling agents to infer it online and transfer coordination experience to new teams.}

\section{Extended Related Work}
\label{app:related}

\subsection{Cross-Task Generalization in Cooperative MARL}

Generalization across team sizes requires policies to accommodate variable numbers of observed entities and available actions. UPDeT aligns target-directed actions with entity representations, allowing the number of target actions to scale with the set of visible entities~\citep{hu2021updet}. InforMARL aggregates information from neighboring agents, goals, and obstacles within a local neighborhood, enabling both decentralized control and value estimation to handle variable numbers of neighbors~\citep{nayak2023scalable}. Beyond differences across episodes, local neighborhoods can also change abruptly when agents join or leave mid-episode; FlickerFusion addresses this setting by training policies on observation variations over entity subsets to adapt to such shifts~\citep{koh2025flickerfusion}.

Handling variable team sizes also raises the question of how to aggregate the influence of other agents. Mean-field MARL approximates interactions among large populations through their average effect~\citep{yang2018mean}, whereas attention-based critics selectively attend to relevant teammates for the current decision~\citep{iqbal2019actor}. However, when multiple coordination relations simultaneously govern an action, the relative importance of each relation can vary across candidate actions. To capture this action-dependent sensitivity, RAEV preserves the shared encoded relations through to the evaluation stage, allowing different candidates in the same state to be constrained by different relations.

Beyond entity representation and aggregation, recurring coordination structures across tasks can be extracted at multiple levels of abstraction. At the interaction level, REFIL captures composable local value structures via randomized entity subsets~\citep{iqbal2021randomized}, while OPT organizes interaction patterns into context-selectable prototypes~\citep{liu2024interaction}. From the perspective of team division of labor, role-based learning enables agents with similar responsibilities to reuse behavioral patterns~\citep{wang2020roma}. Building on this direction, DT2GS and GTR leverage transferable subtasks and role-level inductive biases, respectively, to support cross-task generalization~\citep{tian2023decompose,yao2026rolelevel}. Complementing these approaches, our work focuses on a relational valuation function shared across teams, examining how it assigns values to the candidate consequences available to a member in its current team.

\subsection{Capability-Aware Cooperation}
\label{app:capability_aware_cooperation}

Changes in team composition can introduce unfamiliar teammates with distinct behaviors or conventions. Other-Play exploits game symmetries to reduce reliance on arbitrary conventions learned during self-play~\citep{hu2020other}, whereas Graph-based Policy Learning (GPL) addresses open ad hoc teamwork by modeling teammate actions and joint action values as agents join or leave~\citep{rahman2021towards}. In contrast, all controlled agents in our setting execute a shared policy trained on a single source configuration, while shifts arise from changes in team size, composition, and execution capabilities.

Agents with different execution capabilities may require different actions to fulfill the same role. One approach learns separate policies per agent~\citep{JMLR:v25:23-0488}, while COPA uses a centralized coach with a global view to assign individual strategies as team composition changes~\citep{liu2021coach}. Under parameter sharing, explicit capability descriptors can guide coordination either by conditioning decisions on self and communicated teammate capabilities~\citep{howell2024generalization} or by generating agent-specific parameters through a shared hypernetwork as in CASH~\citep{fu2025capability}. Operating without explicit capability descriptors, RAEV accounts for differing action outcomes across agents by estimating action effects from each agent's local interactions within the current episode.

\subsection{Action Effects and Dynamics Transfer}
\label{app:action_effects_transfer}

Online system identification enables policies to adapt to unknown execution dynamics through interaction. One approach infers physical parameters or latent execution conditions from recent histories: UP-OSI estimates physical parameters from transitions to condition a universal policy~\citep{yu2017preparing}, RMA infers latent execution conditions from recent interactions~\citep{kumar2021rma}, and recent work further structures the latent space by dynamics similarity~\citep{xu2026dynamics}. A complementary line represents dynamics variations via shared features and task-specific coefficients: ALPaCA learns nonlinear features with a prior for online Bayesian regression~\citep{harrison2018meta}, whereas Function Encoders combine shared basis functions linearly and study transfer in function space~\citep{ingebrand2024zero,ingebrand2025function}.

Beyond dynamics identification, action effects also ground decision-making. In single-agent settings, $Q(s,s')$ values state transitions~\citep{edwards2020estimating}, DePO decouples next-state planning from action inference for dynamics transfer~\citep{liu2022plan}, and controllable-effect methods isolate state changes caused by an agent~\citep{corcoll2022disentangling}. In cooperative MARL, COMA introduces a counterfactual baseline to evaluate individual contributions to team return~\citep{foerster2018counterfactual}, while RODE learns effect-based representations to group actions into role-specific spaces~\citep{wang2020rode}.

RAEV bridges online effect estimation and cooperative decision-making. Because observed transitions reflect concurrent multi-agent actions, each agent estimates incremental candidate effects relative to a null-action baseline from completed local interactions. RAEV then expresses these effects and task gaps in units of the estimated reachable scale, enabling the same relational valuation rule to evaluate individual actions across visible relations as team size and agent capabilities vary.

\section{Proofs and Theoretical Analysis}
\label{app:theory}

\subsection{Proof of Proposition~\ref{prop:admissible_magnitude}}
\label{app:proof_prop1}

\begin{proof}\renewcommand{\qedsymbol}{$\blacksquare$}
	From Equation~\eqref{eq:relational_score} and $S(0) = \min_{f \in \mathcal{F}} \beta_f$, the action score and its superlevel sets take the form:
	\begin{equation}
		\begin{gathered}
			L(z) = \min_{f \in \mathcal{F}} \{b_f + w_f^\top z\}, \\
			\{z : L(z) \ge \zeta\} = \bigcap_{f \in \mathcal{F}} \{z : w_f^\top z \ge \zeta - b_f\}.
		\end{gathered}
		\label{eq:superlevel_set}
	\end{equation}
	Thus, for a fixed context, every superlevel set of consequences is an intersection of closed half-spaces. Setting $z = \alpha v$, each constraint becomes $\alpha q_f \ge \zeta - b_f$. Facets with $q_f > 0$ yield the lower bounds $\alpha \ge (\zeta - b_f)/q_f$, whereas facets with $q_f < 0$ yield the upper bounds $\alpha \le (b_f - \zeta)/(-q_f)$. For facets with $q_f = 0$, the constraint holds if and only if $b_f \ge \zeta$. Hence, if any facet satisfies $q_f = 0$ and $b_f < \zeta$, no $\alpha \ge 0$ satisfies all constraints and the admissible set is empty. Otherwise, intersecting the remaining bounds with $\alpha \ge 0$ yields the interval in Equation~\eqref{eq:admissible_interval}. Conversely, when the $q_f = 0$ condition holds, every magnitude $\alpha$ in this interval satisfies all inequalities, establishing sufficiency.
\end{proof}

\subsection{Proof of Theorem~\ref{thm:choice_preservation}}
\label{app:proof_thm1}

\begin{proof}\renewcommand{\qedsymbol}{$\blacksquare$}
	Let $\mathcal{P} \neq \emptyset$ denote a set of one-to-one matched facet pairs $(f, f')$ between the source and target local decisions, such as facets from retained members and corresponding relation types. Similarly, place the matched candidate actions in a one-to-one correspondence across the two configurations. Define the minimum scores over matched facets as:
	\begin{equation}
		C(a) = \min_{(f,f') \in \mathcal{P}} F_f(z_a), \quad
		C'(a) = \min_{(f,f') \in \mathcal{P}} F'_{f'}(z'_a).
	\end{equation}
	By Equation~\eqref{eq:reconfig_decomp}, every matched pair $(f, f') \in \mathcal{P}$ satisfies $F_f(z_a) - \varepsilon_a \le F'_{f'}(z'_a) \le F_f(z_a) + \varepsilon_a$. Taking the minimum over $(f, f') \in \mathcal{P}$ yields $|C'(a) - C(a)| \le \varepsilon_a$. Letting $\delta_a = C'(a) - C(a)$, Equation~\eqref{eq:score_change} gives the exact identity:
	\begin{equation}
		S'(a) = S(a) + d(a) + \delta_a - h(a).
		\label{eq:score_identity}
	\end{equation}
	Because including removed or newly added facets cannot increase the minimum score relative to the matched subset $\mathcal{P}$, we have $S(a) \le C(a)$ and $S'(a) \le C'(a)$, and thus $d(a) \ge 0$ and $h(a) \ge 0$. For any other matched candidate $a \neq a^\star$, applying Equation~\eqref{eq:score_identity} and $|\delta_a| \le \varepsilon_a$ yields:
	\begin{equation}
		\begin{aligned}
			S'(a^\star) - S'(a)
			&= \Delta_a + d(a^\star) - d(a) - h(a^\star) + h(a) \\
			&\quad + \delta_{a^\star} - \delta_a \\
			&\ge \Delta_a + d(a^\star) - d(a) - h(a^\star) + h(a) \\
			&\quad - \varepsilon_{a^\star} - \varepsilon_a.
		\end{aligned}
		\label{eq:margin_lower_bound}
	\end{equation}
	Under Equation~\eqref{eq:choice_preservation}, the right-hand side of~\eqref{eq:margin_lower_bound} is strictly positive, so $S'(a^\star) > S'(a)$. For any newly added candidate $b$, Equation~\eqref{eq:score_identity} and $|\delta_{a^\star}| \le \varepsilon_{a^\star}$ imply $S'(a^\star) \ge S(a^\star) + d(a^\star) - \varepsilon_{a^\star} - h(a^\star)$, which strictly exceeds $S'(b)$ by assumption. Actions removed in the target configuration are unavailable and require no comparison. Subtracting the null-action baseline $S'(0)$ shifts all target candidate scores by the same constant, preserving $a^\star$ as the unique greedy choice.
\end{proof}

\subsection{Proof of Corollary~\ref{cor:estimation_stability}}
\label{app:proof_cor1}

\begin{proof}\renewcommand{\qedsymbol}{$\blacksquare$}
	When all facets are matched one-to-one, $d(a) = h(a) = 0$ for every action $a$; when all candidate actions are matched one-to-one, there are no newly added actions to compare. Combined with $\varepsilon_a \le \varepsilon$ for all $a$, Equation~\eqref{eq:margin_lower_bound} gives the score-margin lower bound $S'(a^\star) - S'(a) \ge \Delta_a - 2\varepsilon$ for every $a \neq a^\star$. Whenever the margin between the best and second-best reference actions exceeds $2\varepsilon$, this lower bound is strictly positive, so $a^\star$ remains the unique greedy choice. If every controlled agent satisfies the margin condition, the joint greedy action is preserved regardless of correlations among agents' estimation errors.
\end{proof}

\paragraph{Tightness of the constant $2$.} Consider three legal candidate consequences $(1,0)$, $(0,1)$, and $(0,0)$, where the last represents the null action. For $\varepsilon>0$, take a linear facet $F(z)=w^\top z$ with $w$ changing from $(3\varepsilon,\varepsilon)$ to $(2\varepsilon,2\varepsilon)$. Each candidate's score changes by at most $\varepsilon$, yet the original $2\varepsilon$ margin collapses to a tie. Duplicating this facet embeds the construction into the two-facet model. Hence, the constant $2$ is tight under a uniform per-facet discrepancy bound.

\subsection{Error Propagation in Relational Valuation}
\label{app:error_bounds}

We compare two sets of estimates for the same team, time step, action support, and entity weights. Let $E_g$ denote the maximum absolute change across all net effects and uncertainty scales within group $g$. The maximum operator satisfies $|\rho'_g - \rho_g| \le E_g$. If both scales satisfy $\rho, \rho' \ge r_0 > 0$, then using $|e| \le \rho$ and $0 \le \sigma \le \rho$ yields:
\begin{equation}
	\begin{gathered}
		|x' - x| \le \frac{|e' - e| + |\rho' - \rho|}{r_0} \le \frac{2E_g}{r_0}, \\
		|u' - u| \le \frac{2E_g}{r_0}.
	\end{gathered}
	\label{eq:norm_effect_bound}
\end{equation}
For any reference entity valid under both estimates, we have $\partial_d \operatorname{asinh}(d/\rho) = 1/\sqrt{\rho^2 + d^2}$ and $\partial_{\log \rho} \operatorname{asinh}(d/\rho) = -d/\sqrt{\rho^2 + d^2}$. Changing the gap $d$ first and the scale $\rho$ second, applying the mean value theorem yields:
\begin{equation}
	|G' - G| \le \frac{|d' - d|}{r_0} + \left|\log\frac{\rho'}{\rho}\right|.
	\label{eq:gap_bound}
\end{equation}
When the validity flag flips, the resulting input change is computed directly.

Let $D$ denote the number of dynamics channels and $B_a = \sum_m \eta_{am}$ be the total entity weight for action $a$. Because the self, direct-target, and background categories each carry at most unit total weight across entity rows, we have $B_a \le 3$. Under our action interface, movement actions have no designated target while directed interactions support only the acting agent and its designated target, tightening this bound to $B_a \le 2$. Let $\delta_x$ and $\delta_u$ denote the maximum errors from Equation~\eqref{eq:norm_effect_bound} over all supported entries, $\delta_n, \delta_\kappa, \delta_\beta$ the maximum entrywise changes in the matched facet readout coefficients, and $N, K$ the maximum absolute values of the original slope and cost coefficients, respectively. Applying the identity $n'x' - nx = (n' - n)x' + n(x' - x)$ along with the same expansion for the cost term, using $|x'| \le 1$ and $0 \le u' \le 1$, and summing over channels and supported entities yields:
\begin{equation}
	\varepsilon_a \le \delta_\beta + D B_a \bigl(\delta_n + \delta_\kappa + N\delta_x + K\delta_u\bigr).
	\label{eq:error_propagation_bound}
\end{equation}

With $B_a$ bounded independently of team size, this bound does not grow explicitly with the number of background entities.

\begin{algorithm}[!t]
	\caption{Centralized Training of RAEV}
	\label{alg:train}
	\small
	\begin{algorithmic}[1]
		\REQUIRE Source task $\mathcal{M}_{00}$, rollout length $T$,
		update epochs $K$, training budget
		
		\STATE Initialize the shared actor $\pi_\Theta$
		and centralized critic $V_\varphi$
		\STATE Calibrate motion scales on $\mathcal{M}_{00}$ if needed
		
		\WHILE{training budget remains}
		\STATE Set $\Theta_{\mathrm{old}}\leftarrow\Theta$
		and save the initial recurrent states and regression statistics
		
		\FOR{$t=0,\ldots,T-1$}
		\STATE Compute legal action scores $L_t^i$ for each
		active agent using the scoring steps of
		Algorithm~\ref{alg:exec}
		\STATE Sample $a_t^i\sim\operatorname{softmax}(L_t^i)$
		under $\Theta_{\mathrm{old}}$ and update each agent's memory
		\STATE Execute $\mathbf{a}_t$ and store the transition, pre-reset next observations, old log probabilities, reset masks, and $V_\varphi(s_t)$
		\ENDFOR
		
		\STATE Compute raw team advantages $A_t^{\mathrm{GAE}}$ and set $R_t\leftarrow A_t^{\mathrm{GAE}}+V_\varphi(s_t)$
		\STATE Standardize advantages for the policy loss over active decisions
		
		\FOR{each sequence minibatch over $K$ epochs}
		\STATE Replay recorded actions from the saved states
		in temporal order, respecting episode resets
		\STATE Compute the clipped policy loss
		$\mathcal L_{\mathrm{clip}}$ and masked transition loss
		$\mathcal L_{\mathrm{dyn}}$
		\STATE Update $\Theta$ by minimizing
		$\mathcal L_{\mathrm{actor}}=
		\mathcal L_{\mathrm{clip}}-c_H\mathcal H(\pi_\Theta)
		+c_d\mathcal L_{\mathrm{dyn}}
		+c_b\mathcal L_b+c_0\mathcal L_0$
		\STATE Fit $V_\varphi(s_t)$ to the return targets $R_t$
		\ENDFOR
		\ENDWHILE
		
		\STATE Save $\widehat\Theta\leftarrow\Theta$
		and the source calibration constants
	\end{algorithmic}
\end{algorithm}

\begin{algorithm}[!t]
	\caption{Decentralized Zero-Shot Execution of RAEV}
	\label{alg:exec}
	\small
	\begin{algorithmic}[1]
		\REQUIRE Frozen actor $\pi_{\widehat\Theta}$,
		source calibration constants, agent $i$
		
		\STATE Reset local memory at the start of each episode
		\STATE Initialize $\Lambda_k\leftarrow\lambda_0 I$ and
		$B_k\leftarrow\lambda_0\vartheta_{0k}$ for each channel $k$
		
		\FOR{each decision step $t=0,1,\ldots$}
		\STATE Observe $o_t^i$ and the legal action set
		$\mathcal A_t^i$
		
		\IF{$t>0$}
		\STATE Update $(\Lambda_k,B_k)$ by recursive ridge
		regression on the last completed transition
		\ENDIF
		
		\STATE Solve $\Lambda_k\widehat\vartheta_k=B_k$
		for each channel $k$
		\STATE Encode local history and visible entities
		to predict the null-action change $b$
		\STATE Estimate each legal action's net effect
		$e_{amk}$ relative to $b$ and its uncertainty $\sigma_{amk}$
		
		\STATE Compute the reachable scale
		$\rho_g\leftarrow\max\{r_g^+,r_g^-,s_g,\epsilon_0\}$
		for each group $g$
		\STATE Normalize $x_{amk}\leftarrow e_{amk}/\rho_g$
		and $u_{amk}\leftarrow\sigma_{amk}/\rho_g$
		\STATE Compute $G_{j\ell}\leftarrow
		\operatorname{asinh}(d_{j\ell}/\rho_{j\ell})$
		for each valid task gap
		
		\STATE Construct $z_a\leftarrow \operatorname{vec}\bigl( \{\eta_{am}x_{amk},\eta_{am}u_{amk}\}_{m,k} \bigr)$
		
		\FOR{each visible relation $j\in\mathcal V$}
		\STATE Generate two affine facets from the local
		context, reachable ranges, and relative gaps $G$
		\STATE Compute $F_{jr}(a)\leftarrow
		\beta_{jr}+w_{jr}^{\top}z_a$
		for each legal $a$ and $r\in\{1,2\}$
		\ENDFOR
		
		\STATE Compute $L_t^i(a)\leftarrow
		\min_{j,r}F_{jr}(a)-\min_{j,r}\beta_{jr}$
		for each legal $a$
		\STATE Execute $a_t^i\in
		\arg\max_{a\in\mathcal A_t^i}L_t^i(a)$
		and cache its features for the next update
		\ENDFOR
	\end{algorithmic}
\end{algorithm}

\section{Training and Zero-Shot Execution of RAEV}
\label{app:algo}

Algorithms~\ref{alg:train} and~\ref{alg:exec} share the same action-scoring procedure. During training, agents sample actions from the policy and replay them in each PPO update. At test time, each agent selects actions greedily and updates its effect estimates using only completed transitions from the current episode. Policy parameters and source calibration constants remain fixed.

\section{Implementation Details of RAEV}
\label{app:implementation}

\subsection{Action-Effect Estimation}
\label{app:effect_details}

Each observed state change reflects the combined effects of the agent's action, other agents' actions, and passive dynamics. To estimate the effects of unexecuted candidates from limited observations, Equation~\eqref{eq:effect_model} represents each action--entity pair via $\phi_{am}$ while sharing the response vector $\vartheta_k$, so updating the estimate along one basis direction informs all actions with components in that direction.

The first seven dimensions of $\phi_{am}$ encode action type, nominal direction, and target relation. Let $A_a = (I_M, I_\varnothing, I_A, d_x, d_y)$ indicate movement, the null action, directed interaction, and nominal direction $(d_x, d_y)$; let $I_s$ indicate self, $I_o = 1 - I_s$, and $I_q$ indicate the action's direct target. With $c = 0.99$, the structural basis is:
\begin{equation}
	\phi^{\mathrm{str}}_{am} = (0.1 I_s I_M,\; c I_s d_x,\; c I_s d_y,\; c I_o d_x,\; c I_o d_y,\; c I_s I_A,\; c I_q I_A)^\top.
	\label{eq:structural_basis}
\end{equation}

To capture state-dependent effects, we form $v_m = [y_0, y_m, I_s]$ using the dynamics observations of self and entity $m$, and apply four affine maps of hidden width $32$, yielding a feature-normalized five-dimensional residual per action--entity pair:
\begin{equation}
	f_{am} = f_{\mathrm{out}}\!\bigl(\mathrm{GELU}\bigl[f_{\mathrm{act}}(A_a) + f_{\mathrm{ent}}(v_m) + I_q f_{\mathrm{tgt}}(v_m)\bigr]\bigr),
	\qquad
	\bar{f}_{am} = \frac{f_{am}}{\sqrt{\|f_{am}\|_2^2 + 10^{-6}}}.
	\label{eq:residual_basis}
\end{equation}
We subtract the null-action residual on each entity (using the stop action as reference in SMAX even when unselectable). Setting $l_{am} = \max(I_s, I_q)$ for directed interactions and $l_{am} = 1$ otherwise, we concatenate the scaled difference with $\phi^{\mathrm{str}}_{am}$:
\begin{equation}
	\phi_{am} = \mathbf{1}\bigl[a \in \mathcal{A}_t \setminus \{\varnothing\}\bigr]
	\begin{bmatrix}
		\phi^{\mathrm{str}}_{am} \\
		0.25\,l_{am}(\bar{f}_{am} - \bar{f}_{\varnothing m})
	\end{bmatrix}.
	\label{eq:full_basis}
\end{equation}

At episode start, RAEV initializes the response estimate to $\vartheta_{0k}$ and the uncertainty matrix to $\sigma_0^2 I/\lambda_0$. For each channel, the prior mean has seven learned coefficients for the structural basis and five coefficients fixed at zero for the residual basis. Online regression updates both sets of response coefficients as observations accumulate.

After executing $a_\ell$, the agent updates Equation~\eqref{eq:recursive_ridge} on the next frame using $\Delta y_{\ell mk} - b_{\ell mk}$, holding the decision-time prediction $b_{\ell mk}$ fixed. An observation is valid ($I_{\ell mk} = 1$, else $0$) when entity $m$ is visible across consecutive frames of the same episode with a valid index and a consistent identity, $a_\ell$ supports channel $k$, and $\|\phi_{\ell m}\|_2^2 > 10^{-8}$. Since one movement alters multiple entities' relative positions, each transition's per-channel weight is split evenly across valid entities:
\begin{equation}
	\omega_{\ell mk} = \frac{I_{\ell mk}}{\max\bigl(1, \sum_{m'} I_{\ell m' k}\bigr)}.
	\label{eq:update_weight}
\end{equation}
If an entity's identity changes, only that entity's current update is skipped while accumulated statistics persist until episode end. On non-reset frames, responses and uncertainties are solved using $\Lambda_{tk} + \nu I$ with $\nu = 10^{-5}$ applied only at solve time.

During training, these transitions also supervise the background model: under the null action or on unsupported channels, the predicted increment in Equation~\eqref{eq:effect_model} reduces to $b_{mk}$, so $\mathcal{L}_{\mathrm{dyn}}$ in Equation~\eqref{eq:effect_losses} retains samples skipped by online regression. We compute $\mathcal{L}_{\mathrm{dyn}}$ on the next frame before auto-reset for active agents and entities remaining visible with consistent identity, applying Huber loss with group averaging across dynamics types with unequal counts. For regularization, $\mathcal{L}_b$ averages squared background increments over visible entities and channels, and $\mathcal{L}_0$ averages squared entries of the prior matrix.

\subsection{Relational Valuation Network}
\label{app:relation_valuation}

For entity $m$ and channel $k$, let $A_{mk} = \bigvee_{a \in \mathcal{A}_t} D_{amk}$ indicate whether any legal action supports that channel. Given the shared reachable scale $\rho_g$ for group $g = g(m,k)$ in Section~\ref{sec:scale_normalization}, reference validity is $I^{\mathrm{valid}}_{mk} = A_{mk} \land [\max(r_g^+, r_g^-) > \epsilon_0]$. The reachability features of $m$ concatenate the normalized directional ranges, uncertainty scale, and both indicators:
\begin{equation}
	C_m = \operatorname{concat}_k \bigl[
	A_{mk} r_g^+/\rho_g,\;
	A_{mk} r_g^-/\rho_g,\;
	A_{mk} s_g/\rho_g,\;
	A_{mk},\;
	I^{\mathrm{valid}}_{mk}
	\bigr].
	\label{eq:reachability_feat}
\end{equation}
We encode task gaps with invalid references as $(0,0)$ and valid zero gaps as $(0,1)$, where the second entry indicates validity.

Let $c_m$ denote the concatenation of the entity embedding and observer GRU state, $l_m$ the local motion and entity features, $t_m$ the raw task coordinates, and $\bar{t}$ their mean over visible entities. Let $G_m$ contain the normalized task gaps and validity flags of entity $m$, with index $0$ denoting the acting agent. The network forms the affected-entity representation $P_m = W_P[c_m, l_0, l_m, t_0, t_m, \bar{t}, C_0, C_m, G_m]$ and relation representation $Q_j = W_Q[l_j, t_j, G_j] + b_Q$, combines them via $H_{mj} = \operatorname{GELU}(P_m + Q_j)$, and generates the affine valuation coefficients:
\begin{equation}
	\begin{aligned}
		n_{mj} &= W_n H_{mj} + b_n, \\
		\kappa_{mj} &= \operatorname{softplus}(W_\kappa H_{mj} + b_\kappa), \\
		\beta_j &= W_\beta H_{0j} + b_\beta.
	\end{aligned}
	\label{eq:valuation_net}
\end{equation}
For each relation $j$, the slope matrix $n_{mj} \in \mathbb{R}^{2 \times D}$ and uncertainty penalty matrix $\kappa_{mj} \in \mathbb{R}_{\geq 0}^{2 \times D}$ have one row per facet and one column per dynamics channel. The self representation $H_{0j}$ determines the two intercepts $\beta_j \in \mathbb{R}^2$. All candidate actions share these coefficients at each decision step.

\section{Experimental Details}
\label{app:experiments}

\subsection{Experimental Environments}
\label{app:environment_representation}

\textbf{Hallway.} Each agent moves forward, moves backward, or waits in its own corridor, with positions ranging from $0$ (the goal) to $16$. The environment reports positions, activity flags, and corridor lengths for all team members. In the main comparison, agents receive no explicit step sizes or control polarities. All agents must reach their respective goals simultaneously within $24$ steps, receiving $r_t = 10$ when all agents arrive on the same step and $0$ on all other steps. An episode fails if any agent arrives early or the time limit is exceeded. The evaluation metric is the synchronization success rate.

\textbf{Cooperative Navigation.} Agents cooperate in 2D space to cover landmarks while avoiding collisions. Each agent observes its own position and velocity, along with the relative positions of teammates and landmarks. Let $d_{\ell,t}^{\min}$ be the distance from landmark $\ell$ to the nearest agent after executing the joint action, and $c_{i,t}$ the number of other agents colliding with agent $i$. Averaging individual rewards yields the team reward:
\begin{equation}
	r_t = -\frac{1}{2}\sum_{\ell} d_{\ell,t}^{\min} - \frac{1}{2N}\sum_{i=1}^{N} c_{i,t}.
	\label{eq:spread_reward}
\end{equation}
At episode end, a landmark is marked occupied if its distance to at least one agent is less than the sum of their radii. The evaluation metric is the fraction of occupied landmarks.

\textbf{SMAX.} In the source configuration, Medivacs heal while other units attack. Each agent observes its own position, the relative positions of other units within sight range, and the health fractions, cooldown states, and unit-type indicators of itself and visible units. RAEV encodes unit affiliation (self, ally, or enemy) while omitting unit-type indicators. Let $\Delta\bar{h}_t^{\mathrm{ally}}$ and $\Delta\bar{h}_t^{\mathrm{enemy}}$ denote the single-step changes in mean allied and enemy health fractions, respectively, where each unit's health is normalized by its maximum health and averaged over its side's initial unit count. The team reward is given by:
\begin{equation}
	r_t = -\Delta\bar{h}_t^{\mathrm{enemy}} + \frac{1}{2}\Delta\bar{h}_t^{\mathrm{ally}} + I_t^{\mathrm{win}},
	\label{eq:smax_reward}
\end{equation}
where $I_t^{\mathrm{win}} = 1$ if all enemies are eliminated while at least one ally survives at the end of step $t$, and $0$ otherwise. The evaluation metric is the win rate, defined as the fraction of episodes ending in victory.

\textbf{Action support and task coordinates.}
The mask $D_{amk}$ indicates whether action $a$ can affect channel $k$ of entity $m$. Illegal actions and the null action have empty support.

\emph{Hallway.} A move affects only the acting agent's distance to its goal. RAEV clips predicted distances at zero and scales each teammate's remaining distance by that teammate's largest observed one-step displacement. All active agents enter $\mathcal{V}$.

\emph{Cooperative Navigation.} Each movement command can affect both velocity components. RAEV estimates velocity changes relative to waiting and normalizes each component by its reachable scale. To normalize relative positions, RAEV tracks an exponential moving average of nonzero squared displacements, initialized with the first such sample and updated with weight $0.2$. Its square root provides the reference scale for spatial gaps.

\emph{SMAX.} Moving changes the agent's absolute position and other visible units' relative positions. Attackers and healers can target any other living unit in range. Targeting $m$ can affect only its health and the agent's cooldown. RAEV infers the sign and magnitude of health changes online and clips absolute positions, health fractions, and normalized cooldowns to $[0,1]$.

\begin{table}[t]
	\centering
	\footnotesize
	\caption{Team scale, step length, and control polarity in Hallway.}
	\label{tab:hallway_tasks}
	\setlength{\tabcolsep}{4.5pt}
	\begin{tabular}{@{}lrrll@{}}
		\toprule
		Setting & Agents & Step (cells) & Polarity & Scenario \\
		\midrule
		Source & 3 & 1--2 & Fixed & \texttt{3a\_base} \\
		\addlinespace[2.5pt]
		Scale & 5 & 1--2 & Fixed & \texttt{5a\_base} \\
		Scale & 8 & 1--2 & Fixed & \texttt{8a\_base} \\
		\addlinespace[2.5pt]
		Capability & 3 & 3--4 & Fixed & \texttt{3a\_fast} \\
		Capability & 3 & 1--2 & Random & \texttt{3a\_rev} \\
		Capability & 3 & 3--4 & Random & \texttt{3a\_fast\_rev} \\
		\addlinespace[2.5pt]
		\textbf{Joint} & 8 & 3--4 & Fixed & \texttt{8a\_fast} \\
		\textbf{Joint} & 8 & 1--2 & Random & \texttt{8a\_rev} \\
		\textbf{Joint} & 8 & 3--4 & Random & \texttt{8a\_fast\_rev} \\
		\bottomrule
	\end{tabular}
\end{table}

\begin{table*}[t]
	\centering
	\footnotesize
	\caption{Team scale and motion parameters in Cooperative Navigation. Each scenario has equal numbers of agents and landmarks.}
	\label{tab:spread_tasks}
	\setlength{\tabcolsep}{6pt}
	\begin{tabular}{@{}lrllll@{}}
		\toprule
		Setting & Agents & Physics Range & Axis Gains & Control Rotation & Scenario \\
		\midrule
		Source & 5 & Source & Isotropic & None & \texttt{5a5l} \\
		\addlinespace[2.5pt]
		Scale & 10 & Source & Isotropic & None & \texttt{10a10l} \\
		\addlinespace[2.5pt]
		Capability & 5 & Agile & Isotropic & None & \texttt{5a5l\_agile} \\
		Capability & 5 & Source & Isotropic & Random & \texttt{5a5l\_rot4} \\
		Capability & 5 & Widened & Anisotropic & None & \texttt{5a5l\_wide\_aniso} \\
		Capability & 5 & Widened & Anisotropic & Random & \texttt{5a5l\_combined} \\
		\addlinespace[2.5pt]
		\textbf{Joint} & 10 & Source & Isotropic & Random & \texttt{10a10l\_rot4} \\
		\textbf{Joint} & 10 & Widened & Anisotropic & None & \texttt{10a10l\_wide\_aniso} \\
		\textbf{Joint} & 10 & Widened & Anisotropic & Random & \texttt{10a10l\_combined} \\
		\bottomrule
	\end{tabular}
\end{table*}

\begin{table*}[!h]
	\centering
	\footnotesize
	\caption{Battle scale and allied composition in SMAX. Enemies consist of equal numbers of Marines and Hydralisks.}
	\label{tab:smax_tasks}
	\setlength{\tabcolsep}{6pt}
	\begin{tabular}{@{}lllll@{}}
		\toprule
		Setting & Scale & Allied Attackers & Allied Healers & Scenario \\
		\midrule
		Source & 8v8 & 3 Marauders, 3 Stalkers & 2 Medivacs & \texttt{8v8\_base} \\
		\addlinespace[2.5pt]
		Scale & 16v16 & 6 Marauders, 6 Stalkers & 4 Medivacs & \texttt{16v16\_base} \\
		\addlinespace[2.5pt]
		Capability & 8v8 & 3 Marines, 3 Hydralisks & 2 Medivacs & \texttt{8v8\_mh} \\
		Capability & 8v8 & 3 Stalkers, 3 Zealots & 2 Medivacs & \texttt{8v8\_sz} \\
		Capability & 8v8 & 1 each of 6 unit types & 2 Medivacs & \texttt{8v8\_tri\_race} \\
		Capability & 8v8 & 6 Marauder-tagged & 2 Marauder-tagged & \texttt{8v8\_unmarked} \\
		Capability & 8v8 & 1 Marauder, 3 Stalkers, 2 Medivac-tagged & 2 Marauder-tagged & \texttt{8v8\_role\_swap} \\
		\addlinespace[2.5pt]
		\textbf{Joint} & 16v16 & 6 Marines, 6 Hydralisks & 4 Medivacs & \texttt{16v16\_mh} \\
		\textbf{Joint} & 16v16 & 6 Stalkers, 6 Zealots & 4 Medivacs & \texttt{16v16\_sz} \\
		\bottomrule
	\end{tabular}
\end{table*}

\subsection{Transfer Scenarios}
\label{app:transfer_tasks}

Tables~\ref{tab:hallway_tasks}--\ref{tab:smax_tasks} list the source $\mathcal{M}_{00}$, scale-only $\mathcal{M}_{10}$, capability-only $\mathcal{M}_{01}$, and joint-shift $\mathcal{M}_{11}$ configurations. In each environment, the same frozen source policy is evaluated on all nine configurations.

\emph{Hallway.} Under positive polarity, action~1 moves the agent toward its goal and action~2 moves it away. Negative polarity reverses these directions and leaves the wait action unchanged. Fixed polarity is positive for all agents. Under random polarity, each agent independently draws its sign uniformly from $\{-1,+1\}$ once per episode.

\emph{Cooperative Navigation.} Source ranges for maximum speed, thrust, mass, and radius are $[0.7,1.3]$, $[3,7]$, $[0.7,1.3]$, and $[0.10,0.16]$. Widened ranges are $[0.5,1.8]$, $[2,9]$, $[0.5,1.8]$, and $[0.08,0.18]$. The agile scenario changes the first three to $[1.8,2.2]$, $[9,11]$, and $[0.4,0.5]$, retaining the source radius range. Axis gains are $(1,1)$ for isotropic thrust and $(0.3,1.8)$ or $(1.8,0.3)$ for anisotropic thrust. The scaled thrust is rotated counterclockwise by $0^\circ$, $90^\circ$, $180^\circ$, or $270^\circ$. When enabled, each agent independently samples the gain pair and rotation angle uniformly once per episode.

\emph{SMAX.} In \texttt{8v8\_tri\_race}, the attackers are a Marine, a Marauder, a Stalker, a Zealot, a Zergling, and a Hydralisk. In \texttt{8v8\_unmarked}, all allies share the Marauder tag, speed, radius, action range, sight range, and base cooldown. In \texttt{8v8\_role\_swap}, two Marauders heal and two Medivacs attack, retaining their original movement and range characteristics.

\subsection{Training Setup}
\label{app:training_protocol}

All methods train on $\mathcal{M}_{00}$ for $50$M environment steps on Hallway and $20$M each on Cooperative Navigation and SMAX, using $128$-step rollouts and $\gamma=0.99$. We evaluate each frozen final policy greedily for $64$ episodes per configuration.

\textbf{RAEV.} Table~\ref{tab:raev_hyperparams} lists benchmark-specific settings. Across tasks, RAEV uses generalized advantage estimation (GAE) with $\lambda=0.95$, gradient norm clipping at $0.5$, a Huber threshold $\delta=1$ for dynamics, $\lambda_0=0.2$, $\sigma_0^2=0.02$, and $\epsilon_0=10^{-6}$. For both facets, the slope, uncertainty penalty, and intercept layers use orthogonal initialization with gains $(0.01,0.01,0.001)$ and biases $(0,-6,0)$, respectively.

\begin{table*}[t]
	\centering
	\footnotesize
	\caption{Default training hyperparameters for RAEV across the three benchmarks.}
	\label{tab:raev_hyperparams}
	\setlength{\tabcolsep}{6pt}
	\begin{tabular}{@{}lccc@{}}
		\toprule
		Hyperparameter & Hallway & Cooperative Navigation & SMAX \\
		\midrule
		Step budget & 50M & 20M & 20M \\
		Envs $\times$ rollout length & $128 \times 128$ & $128 \times 128$ & $64 \times 128$ \\
		Epochs / minibatches & 2 / 4 & 4 / 4 & 4 / 4 \\
		Initial learning rate & $4.5\times10^{-4}$ & $2\times10^{-3}$ & $5\times10^{-4}$ \\
		PPO clip $\epsilon_\pi$ / entropy $c_H$ & 0.15 / 0.01 & 0.2 / 0.003 & 0.2 / 0.01 \\
		Value clip $\epsilon_V$ / loss $c_V$ & 0.15 / 0.5 & 0.2 / 0.5 & 0.2 / 0.5 \\
		Value Huber $\delta_V$ & 10 & $\infty$ & $\infty$ \\
		Dynamics $c_d$ / background $c_b$ / prior $c_0$ & 1 / 10 / 0.001 & 1 / 0.05 / 0.001 & 1 / 0.05 / 0.001 \\
		Dynamic channels / background width & 1 / 64 & 2 / 64 & 4 / 128 \\
		Relational valuation width & 64 & 64 & 64 \\
		Coordinate scaling & $0.5$ units/cell & Position $/2$, velocity unchanged & Health / max unit health \\
		\bottomrule
	\end{tabular}
\end{table*}

\textbf{Baseline implementations.}
All policies mask illegal actions. SMAX actors encode affiliation and target availability but omit unit-type indicators. GTR and OPT use centralized value mixers. Other baselines use MAPPO with centralized critics.

\emph{UPDeT and DT2GS.} UPDeT adds a recurrent memory token. DT2GS combines per-entity Gaussian beliefs and the previous subtask in a GRU. The selected token attends to entities. DT2GS uses eight subtasks on Hallway and four elsewhere. On SMAX, both use five observer outputs for movement and stopping and score each target by averaging its five outputs.

\emph{InforMARL and GTR.} InforMARL embeds distances between visible entities and combines graph and observer features in a GRU. GTR infers one of three roles from local entities and the previous action to condition its recurrent Q-network and mixer. On SMAX, each method scores targets with a shared MLP conditioned on its recurrent state.

\emph{OPT.} OPT learns weights for sparse attention heads, one per interaction prototype. It uses the previous action on Hallway and Cooperative Navigation. On SMAX, OPT scores targets as in UPDeT. GTR and OPT mixers use normalized positions, health fractions, cooldowns, and affiliation. OPT's mixer also uses unit types and all seven CASH-Caps attributes.

\emph{CASH and CASH-Caps.} Both use two self-attention layers, pool entities by role, and update a GRU. On SMAX, query--key inner products score targets. CASH uses a shared affine projection after the GRU. CASH-Caps uses two hypernetworks to generate the projection weights and bias from the agent's descriptor. Its actor encodes each visible entity's descriptor, and its critic receives descriptors for the entire team and, on SMAX, all living opponents.

On Hallway, CASH-Caps encodes corridor lengths and conditions on half the step size and the control sign. Cooperative Navigation uses maximum speed, acceleration divided by $5$, radius divided by $0.15$, mass, and four control-matrix entries for rotation and axis gains. Landmark descriptors are zero. SMAX uses speed, action and sight ranges, base cooldown, signed damage or healing after any role swap, maximum health, and radius, divided elementwise by $(5,10,10,2,20,200,1)$.

\textbf{Baseline training.}
CASH and CASH-Caps share the settings in Table~\ref{tab:baseline_training}. Learning rates decay linearly for both variants and UPDeT on all tasks and for DT2GS on Hallway. Other baseline rates are multiplied by $1-d$ per rollout, with $d=2\times10^{-4}$ for InforMARL on Hallway, $2.5\times10^{-4}$ for GTR on Hallway, and $5\times10^{-5}$ otherwise.

\begin{table*}[!t]
	\centering
	\caption{Default training hyperparameters for the six baselines.}
	\label{tab:baseline_training}
	\footnotesize
	\setlength{\tabcolsep}{3pt}
	\renewcommand{\arraystretch}{1.12}
	\begin{tabular*}{\textwidth}{@{\extracolsep{\fill}}llccrrccc@{}}
		\toprule
		\multicolumn{9}{@{}l}{\textbf{Policy gradients} \quad Adam, GAE $\lambda=0.95$, value loss coefficient $0.5$}\\
		\midrule
		Method & Task & Envs & Epochs / minibatches & Actor LR & Critic LR & PPO clip & Entropy & Grad.\ norm \\
		\midrule
		\multirow{3}{*}{CASH}
		& Hallway & 128 & 2 / 4 & $8\times10^{-4}$ & $8\times10^{-4}$ & 0.15 & 0.010 & 0.5 \\
		& Coop.\ Nav. & 128 & 4 / 4 & $5\times10^{-4}$ & $5\times10^{-4}$ & 0.20 & 0.003 & 1 \\
		& SMAX    & 64  & 4 / 4 & $5\times10^{-4}$ & $5\times10^{-4}$ & 0.20 & 0.010 & 1 \\
		\addlinespace[2pt]
		\multirow{3}{*}{DT2GS}
		& Hallway & 128 & 2 / 2 & $1\times10^{-3}$ & $1\times10^{-3}$ & 0.10 & 0.010 & 0.5 \\
		& Coop.\ Nav. & 128 & 4 / 4 & $2\times10^{-3}$ & $2\times10^{-3}$ & 0.20 & 0.010 & 0.5 \\
		& SMAX    & 64  & 4 / 4 & $2\times10^{-3}$ & $2\times10^{-3}$ & 0.20 & 0.010 & 0.5 \\
		\addlinespace[2pt]
		\multirow{3}{*}{InforMARL}
		& Hallway & 128 & 2 / 4 & $4.5\times10^{-4}$ & $4.5\times10^{-4}$ & 0.15 & 0.010 & 0.5 \\
		& Coop.\ Nav. & 128 & 4 / 4 & $1\times10^{-3}$ & $1\times10^{-3}$ & 0.20 & 0.010 & 10 \\
		& SMAX    & 64  & 4 / 4 & $5\times10^{-4}$ & $5\times10^{-4}$ & 0.20 & 0.010 & 0.5 \\
		\addlinespace[2pt]
		\multirow{3}{*}{UPDeT}
		& Hallway & 128 & 2 / 4 & $3\times10^{-4}$ & $4\times10^{-4}$ & 0.15 & 0.010 & 0.5 \\
		& Coop.\ Nav. & 128 & 4 / 4 & $1\times10^{-3}$ & $1\times10^{-3}$ & 0.20 & 0.010 & 10 \\
		& SMAX    & 128 & 4 / 4 & $3\times10^{-4}$ & $5\times10^{-4}$ & 0.20 & 0.010 & 10 \\
		\bottomrule
	\end{tabular*}
	\par\smallskip
	\begin{tabular*}{\textwidth}{@{\extracolsep{\fill}}llrccccccc@{}}
		\toprule
		\multicolumn{10}{@{}l}{\textbf{Value mixing} \quad Double Q-learning, Adam (GTR), RMSProp (OPT), $64$ environments, linear $\epsilon$ decay from $1$ to $0.05$}\\
		\midrule
		Method & Task & LR & Buffer & Batch & Updates & TD $\lambda$ & $\epsilon$ decay & Target update & Grad.\ norm \\
		\midrule
		\multirow{3}{*}{GTR}
		& Hallway & $3\times10^{-4}$ & 5,000 & 32 & 8 & 0.8 & 4M & $\tau=0.15$ & 1 \\
		& Coop.\ Nav. & $1.532\times10^{-3}$ & 5,000 & 32 & 16 & 0 & 5M & Hard & 10 \\
		& SMAX    & $2\times10^{-3}$ & 5,000 & 32 & 4 & 0 & 1M & Hard & 10 \\
		\addlinespace[2pt]
		\multirow{3}{*}{OPT}
		& Hallway & $5\times10^{-4}$ & 5,000 & 32 & 16 & 0.8 & 4M & $\tau=0.15$ & 1 \\
		& Coop.\ Nav. & $1.722\times10^{-4}$ & 5,000 & 32 & 16 & 0 & 5M & Hard & 10 \\
		& SMAX    & $1\times10^{-3}$ & 5,000 & 128 & 16 & 0 & 1M & Hard & 10 \\
		\bottomrule
	\end{tabular*}
	\par\smallskip
\end{table*}

\subsection{Ablation Setup}
\label{app:ablations}

Each variant changes one component of RAEV. We retrain all five on $\mathcal{M}_{00}$ following Appendix~\ref{app:training_protocol} and evaluate each frozen final policy greedily for $64$ episodes per configuration across all four settings, as in Section~\ref{sec:exp_setup}.

\begin{itemize}
	\item \textbf{w/o Online Identification.} We skip the update in Equation~\eqref{eq:recursive_ridge} and use the learned prior mean and initial covariance throughout each episode. The GRU state and motion history still update at each step.
	
	\item \textbf{w/o Reachable Scaling.} For each run and group $g$, we replace $\rho_g$ with its median valid value from $64$ evaluation episodes of full RAEV on $\mathcal{M}_{00}$. This constant applies throughout training and evaluation. Support masks, validity flags, and motion references derived from observed trajectories remain unchanged.
	
	\item \textbf{w/o Dual Facets.} Each relation uses one affine facet. We retain the minimum over visible relations.
	
	\item \textbf{w/o Min Aggregation.} We take the minimum over both facets within each relation, then average across visible relations. Equation~\eqref{eq:relational_policy} becomes $L_{\mathrm{mean}}(a)=\frac{1}{|\mathcal{V}|}\sum_{j\in\mathcal{V}}\bigl[\min_r F_{jr}(a)-\min_r\beta_{jr}\bigr]$.
	
	\item \textbf{Pooled MLP.} We replace relational valuation with a shared MLP, retaining online identification, reachable scaling, and all auxiliary losses. Separate $64$-dimensional GELU layers encode $[P_m,(x_{amk},u_{amk})_k]$ and $Q_j$. We sum entity encodings with weights $\eta_{am}$ and average relation encodings over $\mathcal{V}$. The MLP scores each action from both summaries and $P_0$ using a single hidden layer of $64$ GELU units. We then subtract the null-action score.
\end{itemize}

\subsection{Identification and Coordination Setup}
\label{app:mechanism_analysis}

\textbf{Action-effect identification.} In $64$ greedy episodes per policy, we compare RAEV with a baseline that fixes regression weights at the prior mean. We report MAE by effective update count, averaged across four runs.

\emph{Hallway.} On \texttt{3a\_fast\_rev}, we measure each legal move's displacement $e^\star$ relative to waiting before reset, holding the state, teammate actions, and randomness fixed. After one update, we also measure direction accuracy for $e^\star\ne 0$.

\emph{Cooperative Navigation.} On \texttt{5a5l\_combined}, we measure each movement command's effect as the difference in next-step velocity between moving and waiting from the same state, holding teammate actions and randomness fixed. We average absolute prediction errors over both axes.

\emph{SMAX.} On \texttt{8v8\_role\_swap}, we measure the target's health change relative to stopping, normalize it by the target's maximum health, and count effective updates to the health channel.

\textbf{Coordination on Hallway.} We use frozen policies trained on \texttt{3a\_base}. For each team reconfiguration and step-size condition, we replay the first $22$ steps of $64$ paired histories per run, then let agents act greedily for two steps.

\emph{Choice stability.} On \texttt{3a\_fast\_rev}, we replace predicted displacements with $e^\star$ and recompute reachable scales, valuation coefficients, and scores, holding history, background predictions, and uncertainty fixed. The margin condition in Corollary~\ref{cor:estimation_stability} holds for $78.16\%$ of decisions on average across runs. The preferred action remains unchanged in all $3{,}019$ decisions satisfying this condition.

\emph{Team reconfiguration.} We add two teammates to three agents one move from their goals, preserving the original agents' histories and capabilities. For RAEV and w/o Min Aggregation, we measure how often agents keep advancing when both newcomers need one step or switch to waiting when one needs two. We also measure synchronization in the second case.

\begin{table*}[!t]
	\centering
	\caption{Zero-shot performance under team-size shifts $\mathcal{M}_{10}$.}
	\label{tab:size_shift_results}
	\vskip 0.08in
	\footnotesize
	\setlength{\tabcolsep}{2pt}
	\renewcommand{\arraystretch}{1.15}
	\newcommand{\entry}[2]{\begin{tabular}{@{}c@{}}#1\\[-2pt]{\scriptsize(#2)}\end{tabular}}
	\newcommand{\bentry}[2]{\begin{tabular}{@{}c@{}}\textbf{#1}\\[-2pt]{\scriptsize(#2)}\end{tabular}}
	\begin{tabular*}{\textwidth}{@{\extracolsep{\fill}}llccccccc@{}}
		\toprule
		Env. & OOD Scenario & RAEV & CASH & DT2GS & GTR & InforMARL & OPT & UPDeT \\
		\midrule
		\multirow{2}{*}{\textbf{Hallway}}
		& \texttt{5a\_base} & \bentry{100.00\,$\pm$\,0.00}{$\uparrow$0.02\%} & \entry{88.67\,$\pm$\,22.66}{$\downarrow$11.33\%} & \entry{94.53\,$\pm$\,9.92}{$\downarrow$5.05\%} & \bentry{100.00\,$\pm$\,0.00}{0.00\%} & \entry{22.27\,$\pm$\,11.15}{$\downarrow$77.73\%} & \entry{48.83\,$\pm$\,34.15}{$\downarrow$51.17\%} & \entry{23.44\,$\pm$\,12.95}{$\downarrow$76.56\%} \\
		& \texttt{8a\_base} & \bentry{100.00\,$\pm$\,0.00}{$\uparrow$0.02\%} & \entry{62.89\,$\pm$\,46.11}{$\downarrow$37.11\%} & \entry{80.08\,$\pm$\,24.45}{$\downarrow$19.57\%} & \entry{99.61\,$\pm$\,0.78}{$\downarrow$0.39\%} & \entry{3.91\,$\pm$\,3.72}{$\downarrow$96.09\%} & \entry{35.16\,$\pm$\,45.01}{$\downarrow$64.84\%} & \entry{3.12\,$\pm$\,5.26}{$\downarrow$96.88\%} \\
		\midrule
		\begin{tabular}{@{}l@{}}\textbf{Coop.}\\\textbf{Nav.}\end{tabular}
		& \texttt{10a10l} & \bentry{99.22\,$\pm$\,0.00}{$\uparrow$0.02\%} & \entry{96.84\,$\pm$\,1.14}{$\downarrow$2.72\%} & \entry{97.85\,$\pm$\,0.79}{$\downarrow$1.60\%} & \entry{97.42\,$\pm$\,1.01}{$\downarrow$2.13\%} & \entry{87.46\,$\pm$\,6.86}{$\downarrow$11.99\%} & \entry{73.87\,$\pm$\,18.10}{$\downarrow$20.99\%} & \entry{97.03\,$\pm$\,0.98}{$\downarrow$2.67\%} \\
		\midrule
		\textbf{SMAX}
		& \texttt{16v16\_base} & \bentry{99.22\,$\pm$\,0.90}{$\uparrow$1.94\%} & \entry{91.41\,$\pm$\,2.71}{$\downarrow$1.46\%} & \entry{93.36\,$\pm$\,3.46}{$\downarrow$0.95\%} & \entry{87.89\,$\pm$\,3.22}{$\uparrow$2.09\%} & \entry{92.58\,$\pm$\,4.11}{$\downarrow$1.25\%} & \entry{94.53\,$\pm$\,3.72}{$\uparrow$3.14\%} & \entry{94.53\,$\pm$\,3.25}{$\downarrow$0.70\%} \\
		\bottomrule
	\end{tabular*}
\end{table*}

\begin{table*}[!t]
	\centering
	\caption{Zero-shot performance under capability shifts $\mathcal{M}_{01}$.}
	\label{tab:capability_shift_results}
	\vskip 0.08in
	\footnotesize
	\setlength{\tabcolsep}{2pt}
	\renewcommand{\arraystretch}{1.15}
	\newcommand{\entry}[2]{\begin{tabular}{@{}c@{}}#1\\[-2pt]{\scriptsize(#2)}\end{tabular}}
	\newcommand{\bentry}[2]{\begin{tabular}{@{}c@{}}\textbf{#1}\\[-2pt]{\scriptsize(#2)}\end{tabular}}
	\begin{tabular*}{\textwidth}{@{\extracolsep{\fill}}llccccccc@{}}
		\toprule
		Env. & OOD Scenario & RAEV & CASH & DT2GS & GTR & InforMARL & OPT & UPDeT \\
		\midrule
		\multirow{3}{*}{\textbf{Hallway}}
		& \texttt{3a\_fast} & \bentry{89.06\,$\pm$\,5.85}{$\downarrow$10.92\%} & \entry{29.30\,$\pm$\,14.28}{$\downarrow$70.70\%} & \entry{28.12\,$\pm$\,16.44}{$\downarrow$71.76\%} & \entry{21.09\,$\pm$\,6.31}{$\downarrow$78.91\%} & \entry{16.41\,$\pm$\,5.18}{$\downarrow$83.59\%} & \entry{17.19\,$\pm$\,8.75}{$\downarrow$82.81\%} & \entry{35.55\,$\pm$\,7.15}{$\downarrow$64.45\%} \\
		& \texttt{3a\_rev} & \bentry{100.00\,$\pm$\,0.00}{$\uparrow$0.02\%} & \entry{14.84\,$\pm$\,4.69}{$\downarrow$85.16\%} & \entry{14.45\,$\pm$\,2.34}{$\downarrow$85.49\%} & \entry{14.45\,$\pm$\,3.91}{$\downarrow$85.55\%} & \entry{14.45\,$\pm$\,2.34}{$\downarrow$85.55\%} & \entry{14.45\,$\pm$\,3.91}{$\downarrow$85.55\%} & \entry{14.45\,$\pm$\,2.34}{$\downarrow$85.55\%} \\
		& \texttt{3a\_fast\_rev} & \bentry{89.06\,$\pm$\,6.12}{$\downarrow$10.92\%} & \entry{3.91\,$\pm$\,0.90}{$\downarrow$96.09\%} & \entry{5.08\,$\pm$\,4.30}{$\downarrow$94.90\%} & \entry{2.34\,$\pm$\,2.02}{$\downarrow$97.66\%} & \entry{3.12\,$\pm$\,2.85}{$\downarrow$96.88\%} & \entry{1.17\,$\pm$\,1.50}{$\downarrow$98.83\%} & \entry{6.25\,$\pm$\,1.28}{$\downarrow$93.75\%} \\
		\midrule
		\multirow{4}{*}{\begin{tabular}{@{}l@{}}\textbf{Coop.}\\\textbf{Nav.}\end{tabular}}
		& \texttt{5a5l\_agile} & \entry{72.11\,$\pm$\,8.81}{$\downarrow$27.31\%} & \entry{80.55\,$\pm$\,2.44}{$\downarrow$19.09\%} & \entry{71.88\,$\pm$\,5.63}{$\downarrow$27.72\%} & \entry{69.69\,$\pm$\,6.47}{$\downarrow$29.99\%} & \entry{81.25\,$\pm$\,5.36}{$\downarrow$18.23\%} & \entry{65.47\,$\pm$\,11.23}{$\downarrow$29.97\%} & \bentry{82.50\,$\pm$\,4.99}{$\downarrow$17.24\%} \\
		& \texttt{5a5l\_rot4} & \bentry{100.00\,$\pm$\,0.00}{$\uparrow$0.81\%} & \entry{28.98\,$\pm$\,1.58}{$\downarrow$70.89\%} & \entry{26.72\,$\pm$\,1.58}{$\downarrow$73.13\%} & \entry{25.39\,$\pm$\,0.16}{$\downarrow$74.49\%} & \entry{28.20\,$\pm$\,2.17}{$\downarrow$71.62\%} & \entry{24.38\,$\pm$\,6.04}{$\downarrow$73.92\%} & \entry{27.66\,$\pm$\,3.04}{$\downarrow$72.25\%} \\
		& \texttt{5a5l\_wide\_aniso} & \entry{96.88\,$\pm$\,1.35}{$\downarrow$2.34\%} & \entry{97.58\,$\pm$\,0.86}{$\downarrow$1.98\%} & \entry{97.58\,$\pm$\,0.30}{$\downarrow$1.87\%} & \entry{96.95\,$\pm$\,1.06}{$\downarrow$2.60\%} & \entry{97.73\,$\pm$\,1.21}{$\downarrow$1.65\%} & \entry{92.19\,$\pm$\,5.56}{$\downarrow$1.39\%} & \bentry{98.05\,$\pm$\,0.97}{$\downarrow$1.65\%} \\
		& \texttt{5a5l\_combined} & \bentry{92.89\,$\pm$\,2.11}{$\downarrow$6.36\%} & \entry{28.28\,$\pm$\,1.04}{$\downarrow$71.59\%} & \entry{23.98\,$\pm$\,3.12}{$\downarrow$75.88\%} & \entry{23.67\,$\pm$\,1.54}{$\downarrow$76.22\%} & \entry{28.13\,$\pm$\,1.11}{$\downarrow$71.69\%} & \entry{23.28\,$\pm$\,4.19}{$\downarrow$75.10\%} & \entry{26.17\,$\pm$\,1.36}{$\downarrow$73.75\%} \\
		\midrule
		\multirow{5}{*}{\textbf{SMAX}}
		& \texttt{8v8\_mh} & \bentry{55.86\,$\pm$\,6.43}{$\downarrow$42.61\%} & \entry{5.08\,$\pm$\,1.50}{$\downarrow$94.52\%} & \entry{7.03\,$\pm$\,4.13}{$\downarrow$92.54\%} & \entry{5.08\,$\pm$\,0.78}{$\downarrow$94.10\%} & \entry{6.25\,$\pm$\,2.85}{$\downarrow$93.33\%} & \entry{5.08\,$\pm$\,4.30}{$\downarrow$94.46\%} & \entry{20.31\,$\pm$\,7.33}{$\downarrow$78.67\%} \\
		& \texttt{8v8\_sz} & \bentry{93.75\,$\pm$\,2.85}{$\downarrow$3.68\%} & \entry{64.84\,$\pm$\,5.78}{$\downarrow$30.10\%} & \entry{64.84\,$\pm$\,0.90}{$\downarrow$31.21\%} & \entry{71.48\,$\pm$\,8.30}{$\downarrow$16.97\%} & \entry{73.44\,$\pm$\,2.85}{$\downarrow$21.66\%} & \entry{77.34\,$\pm$\,10.00}{$\downarrow$15.61\%} & \entry{69.14\,$\pm$\,8.30}{$\downarrow$27.37\%} \\
		& \texttt{8v8\_tri\_race} & \bentry{70.31\,$\pm$\,1.80}{$\downarrow$27.76\%} & \entry{19.53\,$\pm$\,5.34}{$\downarrow$78.95\%} & \entry{18.36\,$\pm$\,8.59}{$\downarrow$80.52\%} & \entry{26.17\,$\pm$\,7.26}{$\downarrow$69.60\%} & \entry{18.75\,$\pm$\,2.85}{$\downarrow$80.00\%} & \entry{23.05\,$\pm$\,7.37}{$\downarrow$74.85\%} & \entry{33.20\,$\pm$\,7.80}{$\downarrow$65.13\%} \\
		& \texttt{8v8\_unmarked} & \bentry{95.31\,$\pm$\,1.28}{$\downarrow$2.08\%} & \entry{81.64\,$\pm$\,2.67}{$\downarrow$11.99\%} & \entry{86.33\,$\pm$\,3.46}{$\downarrow$8.41\%} & \entry{79.30\,$\pm$\,2.67}{$\downarrow$7.89\%} & \entry{73.83\,$\pm$\,6.03}{$\downarrow$21.25\%} & \entry{84.77\,$\pm$\,4.49}{$\downarrow$7.51\%} & \entry{83.20\,$\pm$\,3.91}{$\downarrow$12.61\%} \\
		& \texttt{8v8\_role\_swap} & \bentry{99.22\,$\pm$\,1.56}{$\uparrow$1.94\%} & \entry{90.23\,$\pm$\,4.11}{$\downarrow$2.73\%} & \entry{94.14\,$\pm$\,2.67}{$\downarrow$0.13\%} & \entry{91.02\,$\pm$\,1.50}{$\uparrow$5.73\%} & \entry{94.53\,$\pm$\,2.99}{$\uparrow$0.83\%} & \entry{96.09\,$\pm$\,2.71}{$\uparrow$4.84\%} & \entry{92.58\,$\pm$\,2.34}{$\downarrow$2.75\%} \\
		\bottomrule
	\end{tabular*}
\end{table*}

For RAEV, we match facets by agent and facet index and test Equation~\eqref{eq:choice_preservation} against each alternative. Equation~\eqref{eq:score_change} separates the effects of existing and new relations on the score margin between advancing and waiting. For each switch to waiting, we check whether the updated scores over the original relations alone rank waiting first.

\emph{Step size and timing.} With fixed control directions, two teammates with step sizes $1$ and $2$ each need two moves. We vary the third agent's distance $d\in\{1,\dots,8\}$ and step size $s\in\{1,\dots,4\}$. To synchronize, the agent must wait if $d\le s$ and advance if $s<d\le 2s$. For each of the $20$ reachable conditions, we measure first-action accuracy, team synchronization, and forward-displacement MAE against $-\min(d,s)$ regardless of the chosen action.

At $d=4$ and $s\in\{2,3,4\}$, we fix the valuation coefficients and set $v=z_{\mathrm{move}}/\|z_{\mathrm{move}}\|_2$ and $\zeta=0$. We test whether $\|z_{\mathrm{move}}\|_2$ lies in the interval of Equation~\eqref{eq:admissible_interval} exactly when advancing scores at least as high as waiting.

\section{Additional Experimental Results}
\label{app:additional_results}

\subsection{Zero-Shot Results Under Individual Shifts}
\label{app:single_shift_results}

Tables~\ref{tab:size_shift_results} and~\ref{tab:capability_shift_results} report zero-shot scores under team-size shifts $\mathcal{M}_{10}$ and capability shifts $\mathcal{M}_{01}$. Parentheses show percentage gains ($\uparrow$) or losses ($\downarrow$) relative to each method's mean over the final $10\%$ of source training evaluations.

On \texttt{5a5l\_agile}, control directions stay fixed as the thrust-to-mass ratio rises from $2.31$--$10$ in training to $18$--$27.5$. RAEV achieves $72.11\%$ landmark occupancy, below UPDeT's $82.50\%$ but above the fixed-scale variant's $32.50\%$. The advantage over fixed scaling suggests that measuring distance relative to current reach helps under higher acceleration.

\subsection{Rollout Analysis}
\label{app:rollout_analysis}

\begin{figure*}[!t]
	\centering
	\includegraphics[width=\textwidth]{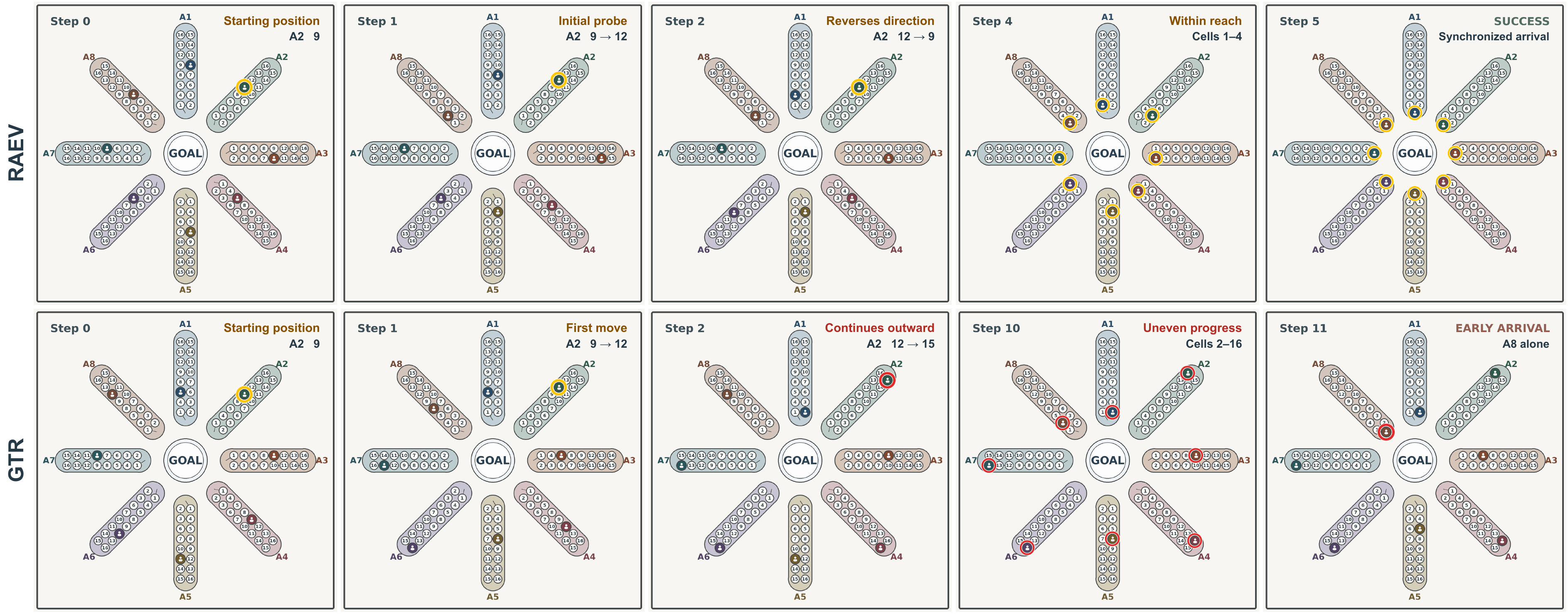}
	\caption{Hallway \texttt{8a\_fast\_rev}: RAEV (top) vs.\ GTR (bottom). Cell numbers indicate distance to the goal.}
	\label{fig:hallway_rollout}
\end{figure*}

\textbf{Hallway.} In Figure~\ref{fig:hallway_rollout}, A2's first move from cell~$9$ to~$12$ reveals reversed controls and a three-cell step. A2 then returns to cell~$9$ under RAEV but retreats to cell~$15$ under GTR. All eight RAEV agents arrive together at step~$5$. Under GTR, A8 arrives at step~$11$ even though a teammate was $16$ cells away at step~$10$.

\begin{figure*}[!t]
	\centering
	\includegraphics[width=\textwidth]{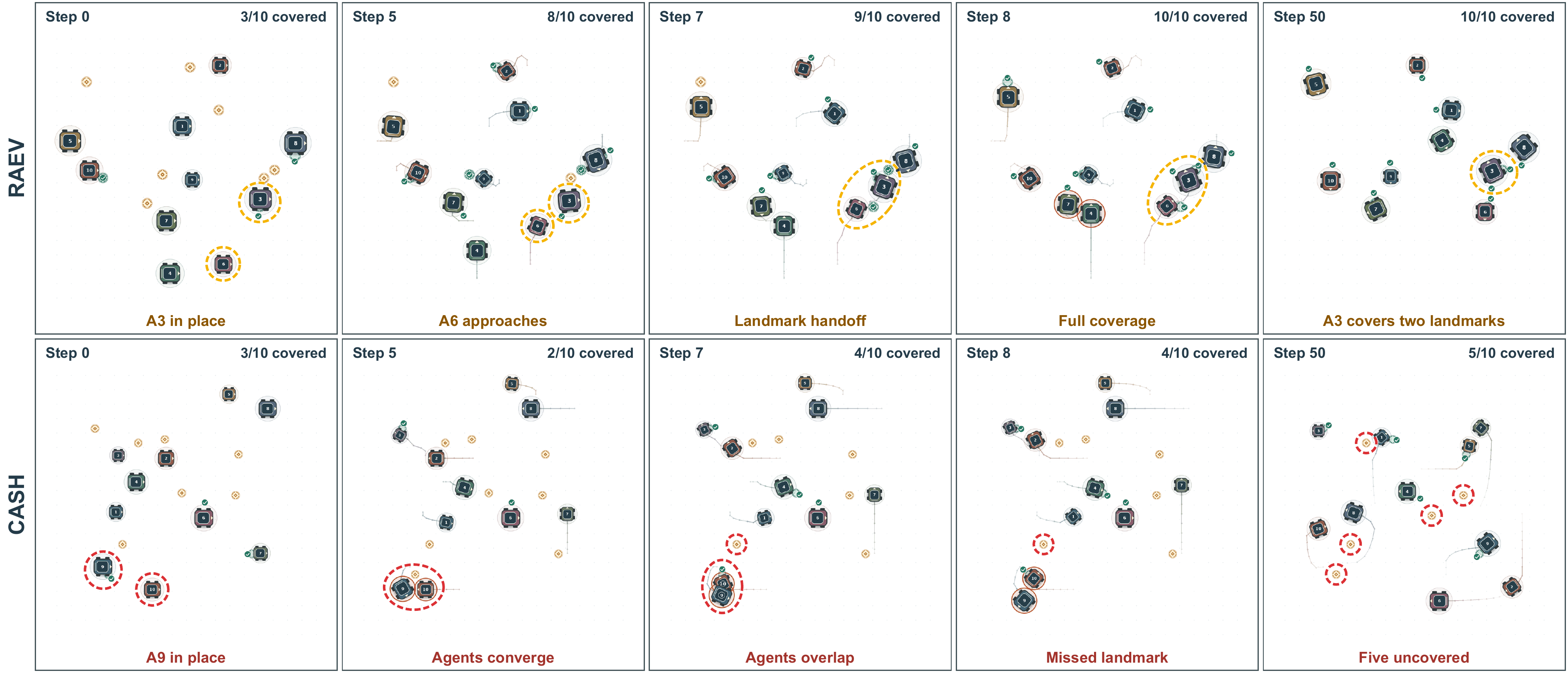}
	\caption{Cooperative Navigation \texttt{10a10l\_rot4}. Circles highlight a handoff under RAEV (top) and crowding under CASH (bottom).}
	\label{fig:spread_rollout}
\end{figure*}

\textbf{Cooperative Navigation.} The teams in Figure~\ref{fig:spread_rollout} start from different positions, each covering $3$ of $10$ landmarks. By step~$5$, RAEV covers $8$ and CASH covers $2$. With RAEV, A6 takes over A3's landmark as A3 moves to cover two adjacent landmarks. A5 reaches the last vacant landmark at step $8$, and all ten remain occupied through step $50$. With CASH, A9 and A10 cluster around one landmark while another nearby stays vacant. CASH finishes with five occupied landmarks.

\begin{figure*}[!t]
	\centering
	\includegraphics[width=\textwidth]{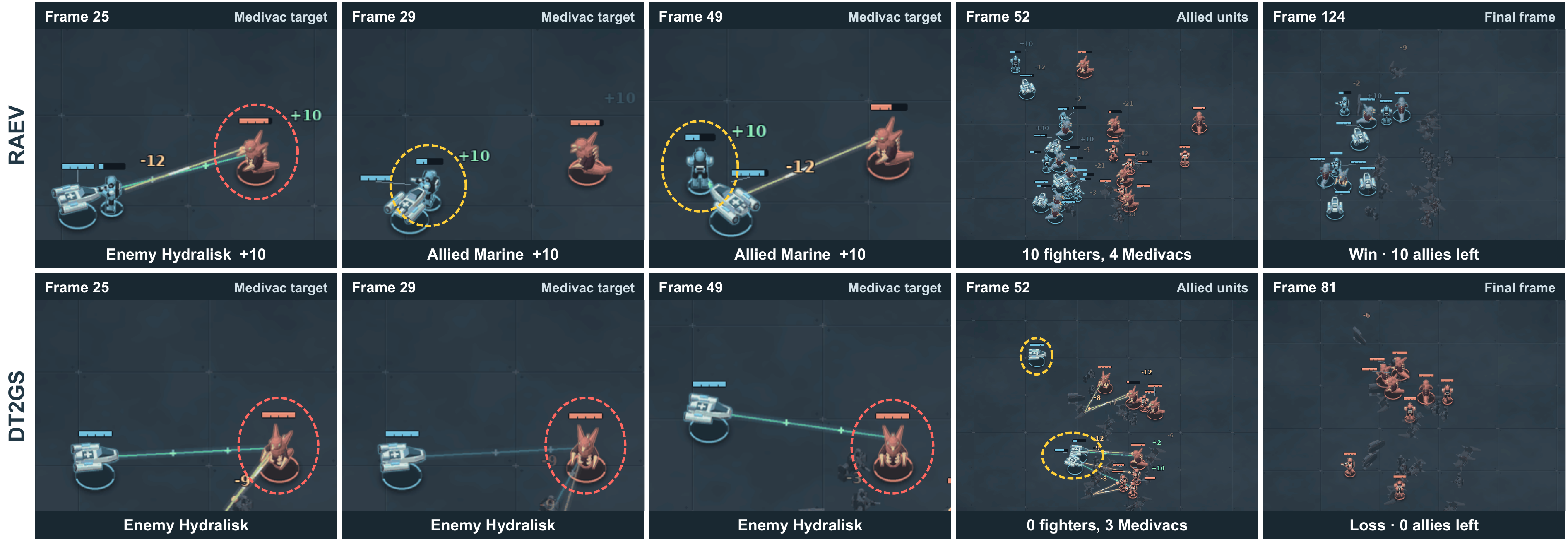}
	\caption{SMAX \texttt{16v16\_mh}. Circles mark Medivac targets in the first three columns and DT2GS's surviving healers in the fourth.}
	\label{fig:smax_rollout}
\end{figure*}

\textbf{SMAX.} Figure~\ref{fig:smax_rollout} tracks the targets of a Medivac near the top of the battlefield. At frame $25$, both policies direct it to an enemy Hydralisk. Under RAEV, the shot restores $10$ health to the Hydralisk. The Medivac then switches to an injured allied Marine, restoring $10$ health at frame $29$ and another $10$ at frame $49$. At both later frames, the Medivac under DT2GS still directs its healing action toward the enemy Hydralisk.

By frame $52$, RAEV retains $10$ of its $12$ combat units and all four Medivacs. DT2GS has lost every combat unit, leaving three Medivacs that can heal but cannot attack. RAEV wins with ten surviving units.

\subsection{Comparison with Capability-Conditioned CASH}
\label{app:cash_caps}

CASH-Caps receives explicit capability descriptors during training and execution, as detailed in Appendix~\ref{app:training_protocol}. We train RAEV and CASH-Caps on $\mathcal{M}_{00}$ with equal step budgets and evaluate both frozen policies on all $24$ target scenarios.

\begin{figure}[!t]
	\centering
	\includegraphics[width=0.9\linewidth]{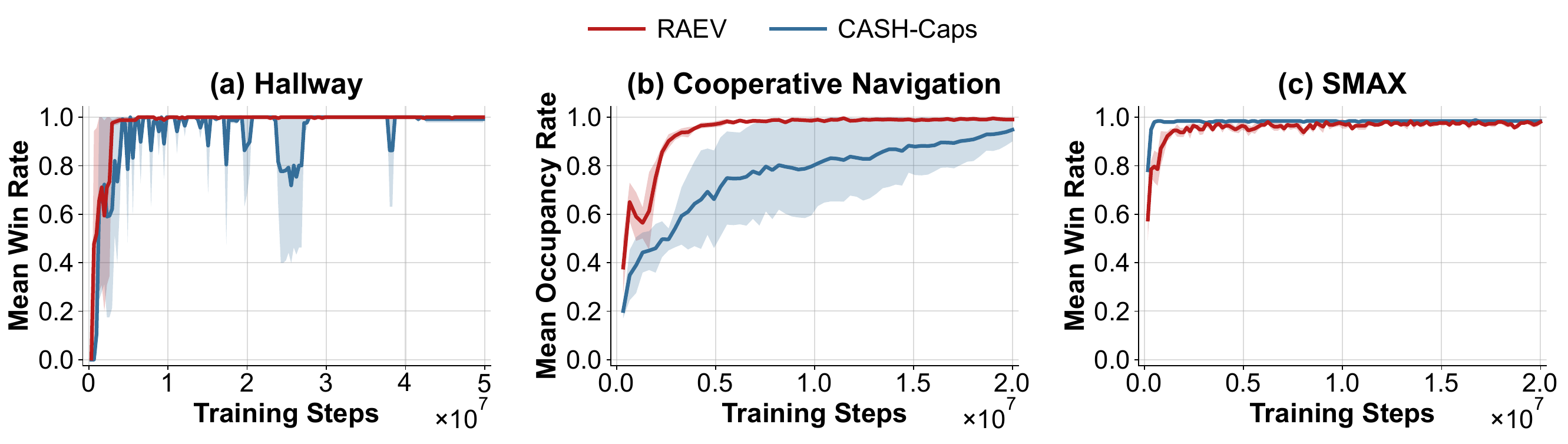}
	\caption{Source-task learning curves for RAEV and CASH-Caps.}
	\label{fig:cash_caps_training}
\end{figure}

Figure~\ref{fig:cash_caps_training} shows similar source-task win rates on Hallway and SMAX. Over the final $10\%$ of evaluations, RAEV and CASH-Caps average $99.98\%$ and $99.22\%$ on Hallway and $97.33\%$ and $98.44\%$ on SMAX, respectively. On Cooperative Navigation, RAEV learns faster and reaches $99.20\%$ landmark occupancy versus $92.95\%$ for CASH-Caps.

\begin{figure}[!t]
	\centering
	\includegraphics[width=0.9\linewidth]{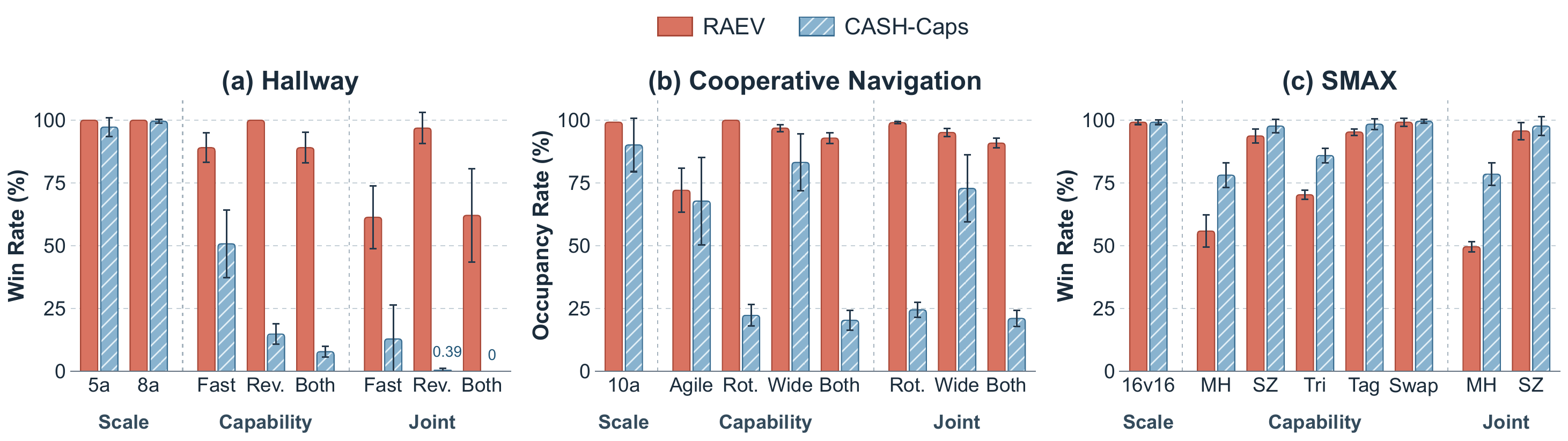}
	\caption{Zero-shot performance of RAEV and CASH-Caps across $24$ target scenarios, ordered as in Tables~\ref{tab:hallway_tasks}--\ref{tab:smax_tasks}.}
	\label{fig:cash_caps_ood}
\end{figure}

In Figure~\ref{fig:cash_caps_ood}, CASH-Caps leads in seven SMAX scenarios and ties RAEV on \texttt{16v16\_base}. With Marines and Hydralisks in \texttt{16v16\_mh}, CASH-Caps wins $78.52\%$ of episodes, compared with $49.61\%$ for RAEV and $7.42\%$ for CASH in Table~\ref{tab:zero_shot_results}. Conditioning on unit capabilities may help CASH transfer across team compositions.

RAEV leads in all $16$ Hallway and Cooperative Navigation scenarios. On eight-agent Hallway, control reversals reduce win rates from $99.61\%$ to $0.39\%$ for CASH-Caps and from $100\%$ to $96.88\%$ for RAEV. On ten-agent Cooperative Navigation, control rotations reduce occupancy from $90.16\%$ to $24.49\%$ for CASH-Caps and from $99.22\%$ to $99.06\%$ for RAEV. RAEV infers how familiar commands affect movement under new controls from observed state changes.

\subsection{Source-Task Training of Ablation Variants}
\label{app:ablation_training}

\begin{figure*}[ht]
	\centering
	\includegraphics[width=0.9\textwidth]{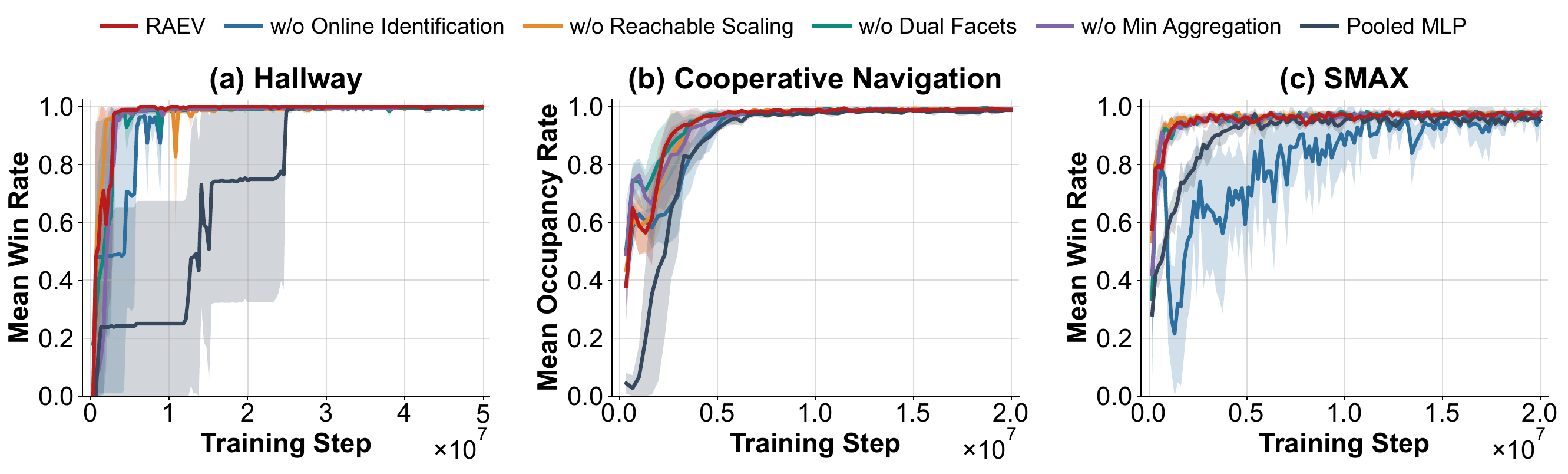}
	\caption{Source-task learning curves for RAEV and its five ablations.}
	\label{fig:ablation_learning_curves}
\end{figure*}

In Figure~\ref{fig:ablation_learning_curves}, we compute early and final scores by averaging the first and last $10\%$ of evaluation points, respectively, rounding the count up. Online identification improves early performance on all three source tasks. The largest gain occurs on SMAX, where RAEV's initial win rate is $86.84\%$ compared with $49.22\%$ without identification. By the end of training, this difference in win rates narrows from $37.62$ to $0.84$ percentage points.

RAEV learns faster than the pooled MLP on all three tasks. On Hallway, their early win rates are $76.81\%$ and $20.51\%$, respectively. Their final win rates reach $99.98\%$ and $100\%$. The pooled MLP also reaches $98.55\%$ occupancy on Cooperative Navigation and a $95.82\%$ win rate on SMAX. The largest early advantage of relational valuation appears on Hallway, where agents must learn to time their arrivals together.

\subsection{Action-Effect Identification on Cooperative Navigation and SMAX}
\label{app:additional_identification}

Figure~\ref{fig:action_effect_identification} compares RAEV with the fixed prior under the protocol in Appendix~\ref{app:mechanism_analysis}. We average errors and accuracies equally across four runs and report sample counts summed across runs.

\begin{figure*}[!t]
	\centering
	\includegraphics[width=0.75\textwidth]{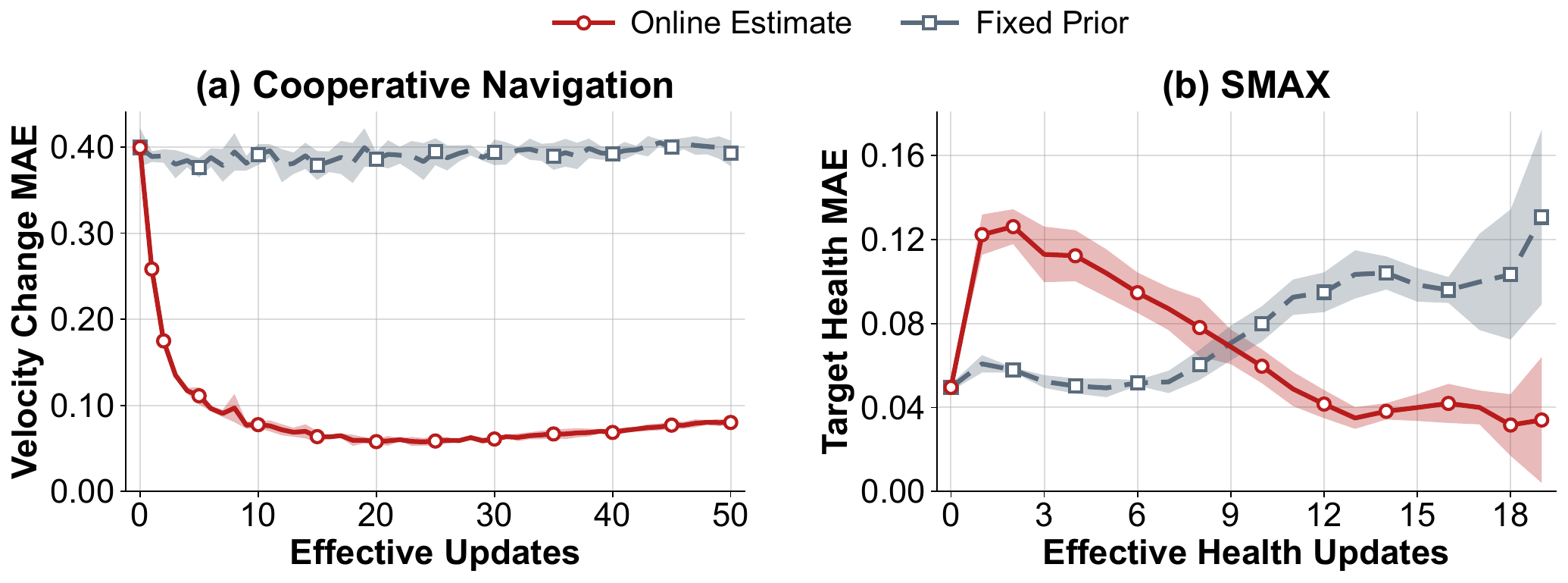}
	\caption{Prediction errors for velocity changes (a) and target health changes (b).}
	\label{fig:action_effect_identification}
\end{figure*}

\textbf{Cooperative Navigation.} On \texttt{5a5l\_combined}, RAEV's velocity-change MAE falls from $0.3995$ to $0.2583$ after one update and to $0.1111$ after five, compared with $0.3890$ and $0.3759$ for the fixed prior. After five updates, cosine similarity reaches $0.8061$ versus $0.0982$, while magnitude MAE falls to $0.1428$ versus $0.3324$. RAEV thus identifies both how control rotations redirect movement and how strongly each command changes velocity.

\textbf{SMAX.} On \texttt{8v8\_role\_swap}, RAEV's health-change MAE rises from $0.0496$ to $0.1261$ over the first two health-channel updates. At the second update, MAE is $0.0698$ when one allied unit selects the target and $0.1813$ when three or more select it. Simultaneous actions may make it harder to isolate each unit's contribution.

After nine updates, RAEV's MAE falls to $0.0689$ versus $0.0707$ for the fixed prior across $3{,}579$ legal target actions from $495$ trajectories. The clearest gain is in distinguishing healing from damage. For the $2{,}950$ nonzero health changes, mean sign accuracy reaches $92.49\%$ for RAEV compared with $68.48\%$ for the fixed prior.

RAEV identifies $86.15\%$ of healing effects and $95.22\%$ of damaging effects. The prior always predicts damage. Among $1{,}711$ nonzero effects from units with swapped roles, sign accuracy is $89.82\%$ for RAEV and $45.36\%$ for the prior.

As the update count rises from $12$ to $19$, the number of legal target actions falls from $829$ to $19$. We track $446$ trajectories with nonzero effects at update counts $0$, $1$, $2$, and $9$, weighting trajectories equally within each run. On this fixed set, RAEV's sign accuracy rises from $58.47\%$ to $92.11\%$ after nine updates. The prior scores $58.47\%$ at both endpoints.


\end{document}